\documentclass{article} 
\usepackage{preprint,times}
\usepackage{graphicx,xcolor}

\usepackage{amsmath,amsfonts,bm}

\def\eqref#1{equation~\ref{#1}}

\def\1{\bm{1}}

\DeclareMathAlphabet{\mathsfit}{\encodingdefault}{\sfdefault}{m}{sl}
\SetMathAlphabet{\mathsfit}{bold}{\encodingdefault}{\sfdefault}{bx}{n}

\usepackage{float}
\usepackage{capt-of}
\usepackage{hyperref}
\usepackage{url}
\usepackage{multirow}
\usepackage{booktabs}
\usepackage{amssymb}
\usepackage{tabularx, array}
\newcolumntype{C}[1]{>{\centering\arraybackslash}m{#1}}
\usepackage{colortbl}
\usepackage{makecell}

\definecolor{modelbg}{RGB}{232,240,254}
\definecolor{modelbg2}{RGB}{242,246,255}
\definecolor{subrowbg}{RGB}{255,246,229}
\newcommand{\subc}[1]{\cellcolor{subrowbg}#1}
\newcommand{\drop}[1]{\textcolor{red}{#1}}
\newcommand{\gain}[1]{\textcolor{green!50!black}{#1}}
\definecolor{oursbg}{RGB}{245,245,245}

\newcommand{\best}[1]{\textbf{#1}}
\newcommand{\second}[1]{\underline{#1}}
\newcommand{\NA}{--}

\usepackage{listings}
\usepackage{placeins}
\usepackage{enumitem}
\usepackage[most]{tcolorbox}

\newtcolorbox{methodbridgebox}[1][]{
	enhanced,
	colback=black!4,
	colframe=black,
	boxrule=1.15pt,
	arc=4pt,
	outer arc=4pt,
	left=5pt,
	right=5pt,
	top=5pt,
	bottom=5pt,
	boxsep=1pt,
	before skip=4pt,
	after skip=6pt,
	#1
}
\newtcolorbox{kgtrajectorybox}[1][]{
	enhanced,
	colback=blue!3,
	colframe=blue!55!black,
	coltitle=white,
	fonttitle=\bfseries,
	title=#1,
	boxrule=1.05pt,
	arc=4pt,
	outer arc=4pt,
	left=6pt,
	right=6pt,
	top=5pt,
	bottom=5pt,
	boxsep=1pt,
	before skip=4pt,
	after skip=6pt
}
\newtcolorbox{boundarycasebox}[1][]{
	enhanced,
	breakable,
	colback=orange!5,
	colframe=orange!65!black,
	coltitle=black,
	fonttitle=\bfseries,
	title=#1,
	boxrule=1.05pt,
	arc=4pt,
	outer arc=4pt,
	left=6pt,
	right=6pt,
	top=5pt,
	bottom=5pt,
	boxsep=1pt,
	before skip=4pt,
	after skip=6pt
}

\title{\fontsize{16}{20}\selectfont Knowledge-Guided On-Policy Self Distillation\\for Medical MLLMs Continual Learning}

\author{Pingyi Miao$^{1}$, Xianlai Chen$^{1}$, Yunbo Wang$^{1}$, Wei Tan$^{1}$, Taixiang Li$^{1}$, Yuxin Peng$^{2}$\\[4pt]
$^{1}$Central South University \qquad $^{2}$Peking University}
\hypersetup{hidelinks,pdftitle={Knowledge-Guided On-Policy Self Distillation for Medical MLLMs Continual Learning},
pdfauthor={Pingyi Miao, Xianlai Chen, Yunbo Wang, Wei Tan, Taixiang Li, Yuxin Peng}}
\begin{document}
\maketitle

\begin{abstract}
Medical multimodal large language models (MLLMs) need continuous adaptation to emerging clinical tasks while preserving previously acquired capabilities, yet collecting high-quality trajectories and designing explicit rewards remain difficult.
On-policy self distillation (OPSD) enables continual learning by supervising the model on trajectories generated via its own evolving policy without complex reward design, but the effectiveness depends on the quality of the teacher-side privileged signal.
In this work, we observe that the challenge in OPSD-based medical MLLMs continual learning is not simply to provide more medical context, but to construct privileged knowledge conditions that yield reliable teacher supervision on uncertain student-generated trajectories.
With this insight, we propose knowledge-guided on-policy self distillation for medical MLLMs continual learning (MedKgSD), a reward-free and external-teacher-free framework that uses biomedical knowledge graphs to construct training-time privileged knowledge conditions for on-policy self-distillation.
For each new task, MedKgSD builds a KG-induced task-level concept space and derives sample-specific privileged conditions from biomedical knowledge relations to interpret student-visited states under structured medical context. 
Since KG-derived conditions can be noisy or mismatched, we introduce token-selective entropy calibration to identify reliable teacher signals on informative student states and distills the calibrated teacher behavior along student-generated trajectories. 
This converts structured medical relations into dense on-policy supervision for new-task adaptation, with prior-policy distillation further reducing the forgetting of previous capabilities.
Experiments across multiple medical MLLM backbones demonstrate that MedKgSD improves the adaptation-retention trade-off in continual medical adaptation.
\end{abstract}
\section{Introduction}
\label{sec:introduction}

Medical multimodal large language models (MLLMs) have made substantial advances in clinical reasoning over heterogeneous medical inputs, including medical images, reports, and diagnostic questions. Recent medical post-training studies show that domain-specific supervision and policy optimization can improve medical visual question answering, report understanding, and diagnostic reasoning~\cite{QoQmed,medr1,medvr}. However, real clinical deployment is rarely limited to a fixed set of tasks, and new clinical tasks, annotation protocols as well as data distributions may continue to emerge after training, thereby requiring medical MLLMs to acquire new capabilities while preserving previously learned medical ability. Existing post-training paradigms only partially satisfy this continual learning requirement, since supervised fine-tuning~\cite{sft,uft} relies on high-quality answers or expert trajectories that are costly to collect and tied to fixed offline data, while reinforcement learning~\cite{algorithms,dapo,swe} provides on-policy adaptation but requires explicit medical rewards that are difficult to design and validate across evolving tasks.

\begin{figure}[!ht]
	\centering
	\includegraphics[width=\textwidth]{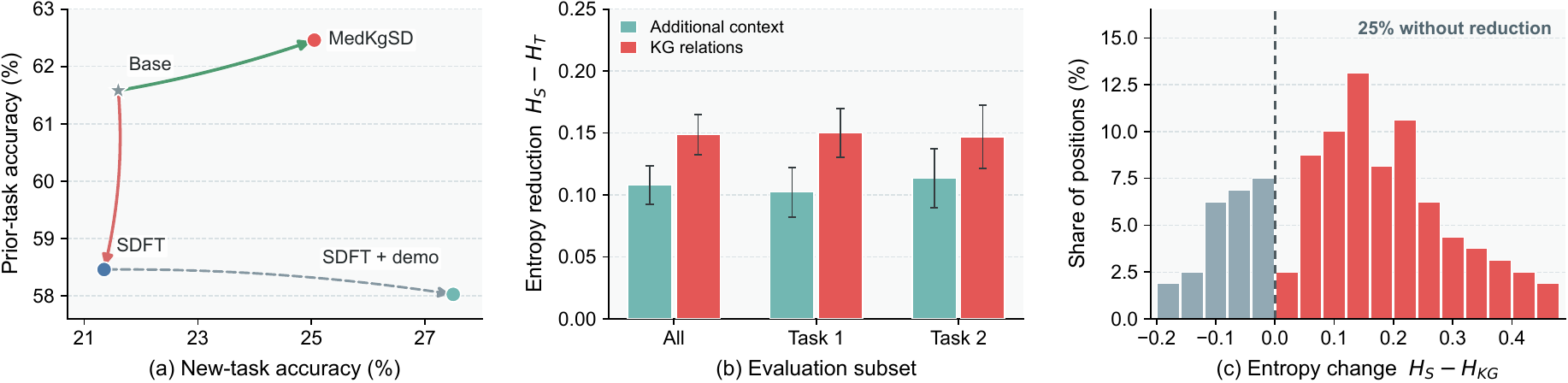}
	\caption{Motivating observations for MedKgSD. (A) SDFT with training-only demonstrations from Qwen-3.5-122B-A10B improves new-task accuracy but lowers prior-task retention. (B) KG-conditioned teachers reduce entropy more than unstructured medical context at uncertain student positions. (C) KG conditioning yields no entropy reduction at 25\% of sampled positions, motivating token-selective calibration.}
	\label{fig:observation}
	\vspace{-10pt}
\end{figure}

A promising direction is on-policy distillation (OPD), which supervises trajectories sampled from the student policy with dense token-level guidance from a teacher, avoiding exclusive reliance on offline expert demonstrations or complex reward function~\cite{policy,minillm,does}.
Recent work further extends this idea to on-policy self-distillation (OPSD), where a same-backbone teacher provides supervision by conditioning on privileged training-time information, such as verified solutions or self-generated targets~\cite{self-distilled-reasoner,reinforcement}, demonstrations~\cite{SDFT}, retrieved or contextual prompts~\cite{OPCD}, and privileged supporting contexts~\cite{GATES}.
This formulation reduces dependence on larger external teacher models, but shifts the central bottleneck from reward design to the construction of high-quality privileged signals.
Existing privileged signals are often tied to a single instance, prompt, or document, and recent analyses show that distillation can degrade when the teacher signal is poorly matched, weakly informative, or overconfident~\cite{RethinkingOPD,ManyFacesOPD,WhySDDegrades}. 
For medical MLLM continual learning, this raises a key question: how can we construct reliable, reusable, and sample-aware privileged signals that guide student-visited states without introducing unstable or misleading teacher supervision?

This work is motivated by a key observation: for on-policy self distillation in medical MLLM continual learning, the teacher-side signal should not merely provide additional medical context, but construct privileged knowledge conditions that can interpret uncertain student trajectories under structured clinical relations.
Such relations are naturally available in biomedical knowledge graphs, which organize diseases, phenotypes, anatomical entities, mechanisms, and treatments into reusable medical structures. 
Under this view, KG-derived knowledge is not used as deploy-time retrieved evidence for the student; instead, it serves as training-time privileged conditions that induce same-backbone teacher policies for self distillation. 
However, KG-derived conditions are not uniformly reliable, as retrieved concepts can be generic, ambiguous, incomplete, or mismatched to the current sample. 
With this insight, we propose knowledge-guided on-policy self distillation for Medical MLLMs continual Learning (MedKgSD), a reward-free and external-teacher-free framework that constructs KG-induced task-level concept spaces, derives sample-specific privileged conditions, and calibrates teacher signals using token-selective teacher-policy entropy. 
The student is trained on its own trajectories to match the calibrated self-teacher, while prior-policy distillation preserves compatibility with previous model behavior.
In summary, our main contributions are as follows:
\begin{itemize}
	\item We propose MedKgSD, a reward-free and external-teacher-free framework that exploits structured biomedical relations as privileged teacher-side conditions, using task-conditioned KG contexts to induce a same-backbone teacher and transform relational knowledge into dense on-policy supervision for uncertain student-generated trajectories.
	
	\item To address noisy or mismatched KG contexts, we introduce token-selective entropy calibration (TSE), which identifies student-visited positions where KG conditioning reduces uncertainty and uses them to weight candidate teacher contexts.
	
	\item Extensive experiments across multiple backbones show that MedKgSD improves the adaptation-retention trade-off over supervised fine-tuning, RL-based optimization, and self distillation fine-tuning for continual adaptation on medical tasks.
\end{itemize}

\section{Related Work}
\label{sec:related-work}

\subsection{Medical MLLM Post-Training}
\label{sec:medical-mllm-post-training}
Medical MLLMs require post-training to adapt general vision-language backbones to clinical images, physiological signals, reports, and diagnostic question answering. Recent medical post-training works, including QoQ-Med~\cite{QoQmed}, Med-R1~\cite{medr1}, MedTVT-R1~\cite{medtvt}, and MedVLThinker~\cite{medvlthinker}, further enhance medical reasoning, modality understanding, and diagnostic reliability through clinical instruction tuning and reinforcement-style reasoning optimization. Despite these advances, existing objectives remain largely tied to offline answer imitation or task-specific reward construction, which becomes less attractive in continual learning where each new clinical task requires both adaptation and retention. In contrast, on-policy self distillation provides a reward-free alternative by supervising the model on trajectories induced by its own current policy~\cite{SDFT, copsd, self-distilled-reasoner}.

\subsection{On-Policy Self-Distillation with Privileged Context}
\label{sec:on-policy-self-distillation}

On-policy self distillation improves model adaption by supervising trajectories sampled from its own current policy, thereby reducing the off-policy mismatch of supervised fine-tuning without explicit reward design. Recent works, including SDFT~\cite{SDFT}, COPSD~\cite{copsd}, Self-Distilled Reasoner~\cite{self-distilled-reasoner}, OPCD~\cite{OPCD}, and $\pi$-Play~\cite{piplay}, show that a same-scale or self-derived teacher can provide dense token-level guidance when conditioned on demonstrations, verified traces, contextual prompts, or self-generated artifacts. These methods turn otherwise sparse, static, or unavailable supervision into feedback on student-visited states, but their effectiveness depends on whether the privileged context provides reliable information gain and remains compatible with the student policy~\cite{RethinkingOPD,ManyFacesOPD,UniSD}.
This limitation is more pronounced in medical continual learning, where the teacher signal should reflect reusable clinical relations rather than task-local hints or brittle prompt conditions. 
Therefore, MedKgSD grounds the privileged teacher context in structured biomedical knowledge and calibrates it with teacher-policy uncertainty, enabling the self-teacher to provide domain-relevant supervision on student-generated trajectories.

\subsection{Biomedical Knowledge Graphs for Reasoning}
\label{sec:medical-KG}

Biomedical knowledge graphs~\cite{primekg,umls} organize clinical and biological concepts through structured relations among diseases, phenotypes, anatomical entities, molecular mechanisms, drugs, and treatments. 
Recent knowledge-enhanced medical AI works use such graphs to support entity normalization, clinical retrieval, medical question answering, report understanding, and knowledge-grounded reasoning~\cite{agenticmedkg,multimodalconcept,amanda,reasoningenhance}. 
These methods show that structured knowledge can provide reusable domain priors beyond isolated task labels, but most of them treat the graph as an external retrieval source, static feature augmentation, or additional input context~\cite{medrag,medikal,knowledge}. 
This leaves underexplored how biomedical knowledge can be transformed into a training-time supervision signal for continual medical MLLM adaptation. 
Therefore, MedKgSD uses structured biomedical relations to induce a knowledge-conditioned self-teacher and distills its calibrated behavior into the student on self-generated trajectories.

\begin{figure*}[!ht]
	\centering 
	\includegraphics[width=\textwidth]{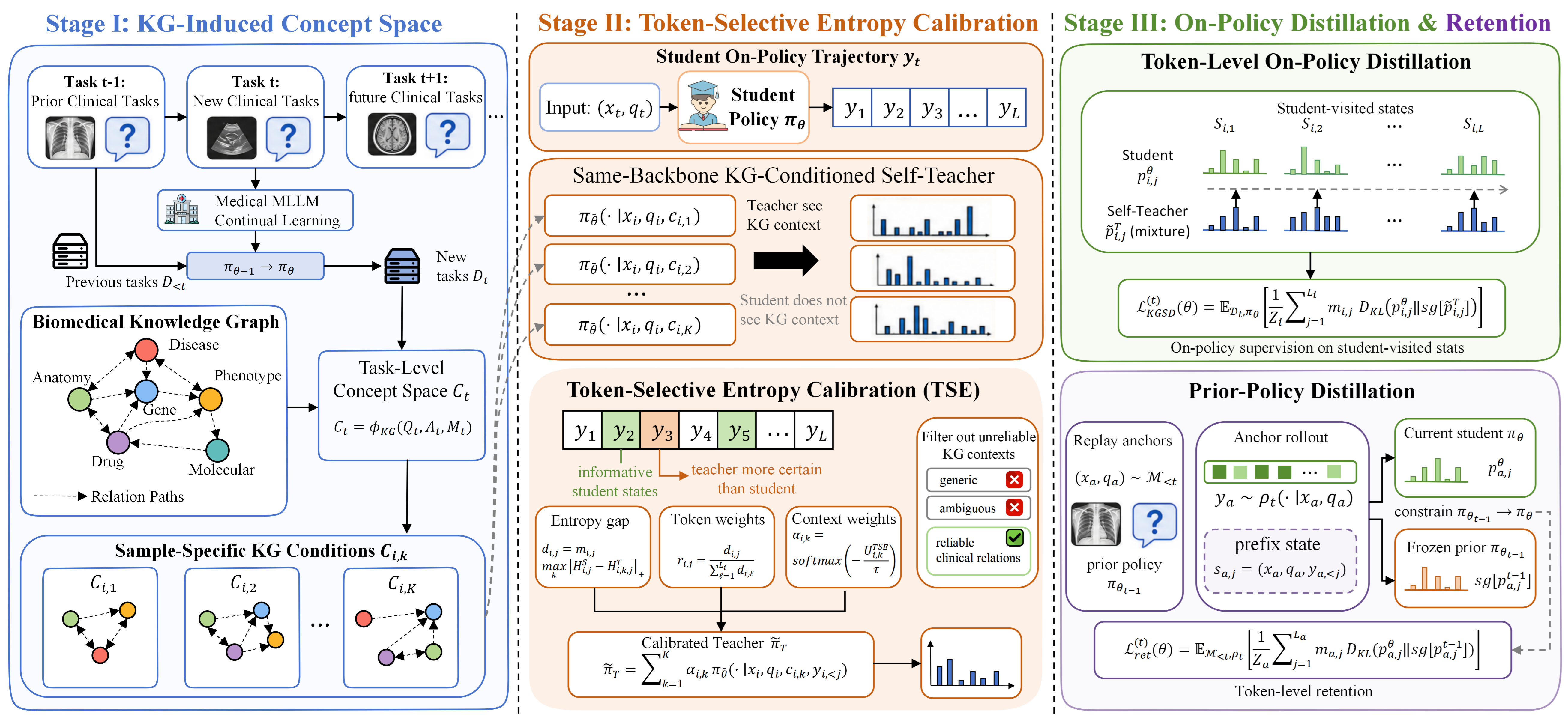}
	\caption{Overview of MedKgSD. The student first generates on-policy trajectories without access of KG, while the same backbone is reused as a teacher under multiple KG-derived privileged contexts. Token-selective entropy calibration weights these teacher policies by their confidence, and the resulting knowledge-conditioned supervision is distilled back to the student together with a prior-policy retention.}       
	\label{fig:medkgsd}
	\vspace{-8pt}       
\end{figure*}

\section{Method}
\label{sec:method}

\subsection{Problem Formulation}
\label{sec:problem-formulation}

We study continuous learning for medical MLLMs. The model receives a sequence of medical tasks
\(\mathcal{D}_1,\ldots,\mathcal{D}_T\), where each task \(\mathcal{D}_t=\{(x_i,q_i,a_i)\}\) consists of a multimodal clinical input \(x_i\), a question or instruction \(q_i\), and an answer \(a_i\). At stage \(t\), the model need adapt to \(\mathcal{D}_t\) without erasing capabilities acquired from \(\mathcal{D}_{<t}\).
Let \(\pi_{\theta}\) denote the current student policy. Supervised fine-tuning optimizes the likelihood of offline answers, \(\log \pi_{\theta}(a_i\mid x_i,q_i)\), and is therefore off-policy: the supervision trajectory is fixed by the dataset rather than induced by the current model. Reinforcement learning provides an on-policy alternative, but requires a reward \(r(x,q,y)\) that is difficult to define, validate, and scale in medical domains. We seek an on-policy self distillation signal induced by structured biomedical knowledge, without external teacher models or explicit reward engineering.

At stage \(t\), the post-training problem can be viewed as updating \(\pi_{\theta_{t-1}}\) to \(\pi_{\theta_t}\). Let \(\bar{\theta}\) denote a frozen or temporally smoothed teacher copy, \(\mathcal{C}_t\) a task-level KG concept space, \(c_{i,k}\) a candidate context for sample \(i\), \(y_i\) a student-generated trajectory, and \(s_{i,j}=(x_i,q_i,y_{i,<j})\) a student-visited prefix state. We use \(U^{\mathrm{TSE}}_{i,k}\) and \(\alpha_{i,k}\) to denote the token-selective teacher uncertainty and the resulting context weight, respectively. Under this notation, the method answers the following formulation-level questions:

\begin{methodbridgebox}[colback=white]
	\small
	\begin{itemize}[
		leftmargin=*,
		label=\ensuremath{\circ},
		itemsep=2pt,
		parsep=0pt
		]
		\item \textbf{How is a privileged self-teacher induced? (Sec.~\ref{sec:teacher-induction})} MedKgSD constructs KG-derived privileged conditions \(c_{i,k}\subset\mathcal{C}_t\) from structured biomedical relations and exposes them only to same-backbone teacher policies \(\pi_{\bar{\theta}}\), while the student receives only the original input \((x_i,q_i)\).
		\item \textbf{Where is the teacher signal reliable? (Sec.~\ref{sec:entropy-calibration})} Token-selective entropy evaluates KG-conditioned teachers on student-visited prefix states \(s_{i,j}\), identifies states where structured knowledge reduces student uncertainty, and converts the resulting teacher uncertainty into context weights \(\alpha_{i,k}\).
		\item \textbf{How is continual adaptation optimized? (Sec.~\ref{sec:onpolicy-cl})} The student distills the entropy-calibrated teacher distribution on its own generated trajectory, while prior-policy distillation on replay anchors constrains drift from \(\pi_{\theta_{t-1}}\) to \(\pi_{\theta_t}\).
	\end{itemize}
\end{methodbridgebox}

\subsection{Knowledge-Conditioned Self-Teacher Induction}
\label{sec:teacher-induction}

The central design choice of MedKgSD is to expose KG-derived privileged knowledge conditions only to the teacher side. In medical continual learning, student trajectories often contain uncertain, incomplete, or partially formed clinical decisions. Conditioning a same-backbone teacher on structured biomedical relations allows these student-visited states to be interpreted under reusable medical semantics, while keeping the deployed student input unchanged. 
In practice, we instantiate the KG with PrimeKG~\cite{primekg}, a large-scale precision-medicine knowledge graph that integrates multiple biomedical resources and provides relation paths across diseases, phenotypes, anatomical entities, biological mechanisms, pathways, drugs, and treatment-related concepts.
For an incoming task \(\mathcal{D}_t\), we first induce a task-level concept space
\begin{equation}
	\label{eq:concept-space}
	\mathcal{C}_t = \Phi_{\mathrm{KG}}(Q_t, A_t, M_t),
\end{equation}
where \(Q_t\) denotes the task-level question semantics, \(A_t\) denotes the answer or label vocabulary, \(M_t\) denotes the medical modality or task description, and \(\Phi_{\mathrm{KG}}\) maps these task cues to KG-derived biomedical concepts and relations. The concept space in Eq.~\ref{eq:concept-space} specifies task-relevant medical knowledge, but does not encode the gold answer for any individual sample.
For a sample \((x_i,q_i)\), we derive a set of candidate knowledge contexts
\begin{equation}
	\label{eq:candidate-contexts}
	c_{i,1},\ldots,c_{i,K} \subset \mathcal{C}_t .
\end{equation}
Each context in Eq.~\ref{eq:candidate-contexts} contains a compact set of biomedical concepts and relation paths. Conditioning the model copy on \(c_{i,k}\) induces a context-specific self-teacher policy,
\begin{equation}
	\label{eq:self-teacher}
	\pi_{\bar{\theta}}(\cdot \mid x_i,q_i,c_{i,k}),
\end{equation}
where \(\bar{\theta}\) denotes a temporally smoothed or frozen copy of the current model. The policy in Eq.~\ref{eq:self-teacher} receives the privileged KG-derived context, whereas the student policy receives only the standard task input \((x_i,q_i)\).
Details of KG concept construction, context selection, and teacher-student prompt are provided in Appendix~\ref{sec:app_kg_construction} and Appendix~\ref{sec:app_prompt_templates}.

\subsection{Token-Selective Entropy Calibration}
\label{sec:entropy-calibration}

Not every KG-derived context is equally informative for a given sample, and not every token in a student trajectory is equally useful for judging that context. A concept context may be too generic, weakly related to the input evidence, or ambiguous among multiple biomedical entities. Averaging teacher uncertainty over the whole trajectory can dilute the states where the KG-conditioned teacher actually changes the local policy. We therefore calibrate the sample-level knowledge condition with token-selective entropy (TSE): the context score is estimated from student-visited states where the KG-conditioned teacher is more certain than the student under the same prefix.
The student first generates an on-policy trajectory
\begin{equation}
	\label{eq:student-trajectory}
	y_i=(y_{i,1},\ldots,y_{i,L_i}) \sim \pi_{\theta}(\cdot\mid x_i,q_i).
\end{equation}
For each prefix state, we evaluate both the student and the KG-conditioned teacher under teacher forcing:
\begin{equation}
	\label{eq:prefix-policies}
	p^{S}_{i,j}=\pi_{\theta}(\cdot\mid x_i,q_i,y_{i,<j}),\qquad
	p^{T}_{i,k,j}=\pi_{\bar{\theta}}(\cdot\mid x_i,q_i,c_{i,k},y_{i,<j}).
\end{equation}
The student distribution \(p^{S}_{i,j}\) and the teacher distribution \(p^{T}_{i,k,j}\) in Eq.~\ref{eq:prefix-policies} are defined on the same student-generated prefix; the teacher-side input additionally contains the privileged KG context \(c_{i,k}\). Let
\begin{equation}
	\label{eq:token-entropies}
	H^{S}_{i,j}=H(p^{S}_{i,j}),\qquad
	H^{T}_{i,k,j}=H(p^{T}_{i,k,j}),
\end{equation}
where \(H(\cdot)\) denotes next-token entropy. TSE first identifies states where some KG-conditioned teacher becomes more certain than the student. With \(m_{i,j}\in\{0,1\}\) denoting the valid trajectory-token mask, we define
\begin{equation}
	\label{eq:tse-information}
	d_{i,j}
	=
	m_{i,j}
	\max_{k}
	\left[
	H^{S}_{i,j}-H^{T}_{i,k,j}
	\right]_{+},
\end{equation}
where \([z]_{+}=\max(z,0)\). A large \(d_{i,j}\) indicates that at least one KG context induces a sharper teacher distribution at state \(s_{i,j}\). We then normalize these scores into token-selection weights:
\begin{equation}
	\label{eq:tse-token-weights}
	r_{i,j}
	=
	\begin{cases}
		\dfrac{d_{i,j}}{\sum_{\ell=1}^{L_i}d_{i,\ell}},
		& \sum_{\ell=1}^{L_i}d_{i,\ell}>0,\\[8pt]
		\dfrac{m_{i,j}}{\sum_{\ell=1}^{L_i}m_{i,\ell}},
		& \text{otherwise}.
	\end{cases}
\end{equation}
The fallback in Eq.~\ref{eq:tse-token-weights} recovers whole-trajectory averaging only when no teacher context reduces student uncertainty on the current trajectory.

For each candidate context, TSE uses the token-weighted teacher entropy \(\sum_{j=1}^{L_i}r_{i,j}H^{T}_{i,k,j}\), denoted \(U^{\mathrm{TSE}}_{i,k}\) elsewhere, as the context score and converts it into a context weight:
\begin{equation}
	\label{eq:entropy-weights}
	\alpha_{i,k}
	=
	\frac{
		\exp\!\left(-(\sum_{j=1}^{L_i}r_{i,j}H^{T}_{i,k,j})/\tau\right)}
	{\sum_{k'=1}^{K}
		\exp\!\left(-(\sum_{j=1}^{L_i}r_{i,j}H^{T}_{i,k',j})/\tau\right)} .
\end{equation}
A low token-weighted entropy score means that context \(c_{i,k}\) induces a more decisive teacher policy on the states where KG conditioning is informative relative to the student. This score estimates the usefulness of the teacher signal, not the factual correctness of the KG context. The temperature \(\tau\) controls the sharpness of the context weighting. The entropy-calibrated self-teacher is the mixture
\begin{equation}
	\label{eq:entropy-mixture}
	\tilde{\pi}_{T}(\cdot\mid x_i,q_i,y_{i,<j})
	=
	\sum_{k=1}^{K}
	\alpha_{i,k}
	\pi_{\bar{\theta}}(\cdot\mid x_i,q_i,c_{i,k},y_{i,<j}).
\end{equation}
This formulation treats entropy as a policy-level uncertainty measure, not as an entity-linking confidence score. The weights in Eq.~\ref{eq:entropy-weights} emphasize the knowledge conditions that make the self-teacher in Eq.~\ref{eq:entropy-mixture} more decisive on informative student-visited states. TSE is used only to calibrate the context mixture; it does not restrict the later distillation loss to selected tokens.

\subsection{On-Policy Self-Distillation for Continual Learning}
\label{sec:onpolicy-cl}
\label{sec:kgsd}
\label{sec:continual-objective}
The entropy-calibrated mixture in Eq.~\ref{eq:entropy-mixture} defines the teacher distribution, but the student should learn from this signal only on states induced by its own policy. We therefore use the calibrated teacher as an on-policy distillation target and add a prior-preserving constraint for sequential learning. Let \(p^{\theta}_{i,j}=\pi_{\theta}(\cdot\mid x_i,q_i,y_{i,<j})\), \(\tilde{p}^{T}_{i,j}=\tilde{\pi}_{\bar{\theta}}(\cdot\mid x_i,q_i,y_{i,<j})\), and \(Z_i=\sum_{j=1}^{L_i}m_{i,j}\). The KGSD objective is
\begin{equation}
	\label{eq:kgsd}
	\mathcal{L}_{\mathrm{KGSD}}^{(t)}(\theta)
	=
	\mathbb{E}_{\mathcal{D}_t,\pi_{\theta}}
	\!\left[
	\frac{1}{Z_i}\sum_{j=1}^{L_i}
	m_{i,j}\,
	D_{\mathrm{KL}}\!\left(
	p^{\theta}_{i,j}
	\Vert
	\operatorname{sg}[\tilde{p}^{T}_{i,j}]
	\right)
	\right].
\end{equation}
Here the expectation is over \((x_i,q_i)\sim\mathcal{D}_t\) and a student trajectory \(y_i\sim\operatorname{sg}[\pi_{\theta}(\cdot\mid x_i,q_i)]\). Unlike answer-level imitation, Eq.~\ref{eq:kgsd} transfers how structured biomedical knowledge changes the teacher distribution along student-visited states. The supervision is both on-policy and concept-structured: it is evaluated on trajectories induced by the current student, while the target behavior is induced by biomedical relations in the KG.

\noindent\textbf{Prior-preserving retention.}
To support continual learning, we preserve prior capabilities by distilling from the model before the current adaptation stage. Let \(\pi_{\theta_{t-1}}\) denote the policy after learning task \(t-1\), and let \(\mathcal{M}_{<t}\) denote a small set of anchor examples from previous tasks. For an anchor input \((x_a,q_a)\), let \(p^{\theta}_{a,j}=\pi_{\theta}(\cdot\mid x_a,q_a,y_{a,<j})\), \(p^{t-1}_{a,j}=\pi_{\theta_{t-1}}(\cdot\mid x_a,q_a,y_{a,<j})\), and \(Z_a=\sum_{j=1}^{L_a}m_{a,j}\). The prior-preserving objective is
\begin{equation}
	\label{eq:retention}
	\begin{aligned}
		\mathcal{L}_{\mathrm{ret}}^{(t)}(\theta)
		&=
		\mathbb{E}_{\mathcal{M}_{<t},\rho_t}
		\!\left[
		\frac{1}{Z_a}\!\sum_{j=1}^{L_a} m_{a,j}
		D_{\mathrm{KL}}\!\big(
		p^{\theta}_{a,j}
		\Vert
		\operatorname{sg}[p^{t-1}_{a,j}]
		\big)
		\right].
	\end{aligned}
\end{equation}
Here the expectation is over replay anchors \((x_a,q_a)\sim\mathcal{M}_{<t}\) and replay trajectories \(y_a\sim\rho_t(\cdot\mid x_a,q_a)\). The retention term is enabled only when \(t>1\). The objective in Eq.~\ref{eq:retention} does not introduce an external teacher. It constrains the current policy to remain compatible with its own previous behavior while the KG-conditioned self-teacher guides adaptation to the new task.
The full training objective at stage \(t\) is
\begin{equation}
	\label{eq:full-objective}
	\mathcal{L}^{(t)}(\theta)
	=
	\mathcal{L}_{\mathrm{KGSD}}^{(t)}(\theta)
	+
	\lambda \mathcal{L}_{\mathrm{ret}}^{(t)}(\theta),
\end{equation}
where \(\lambda\) is set to 0.05 for control prior preservation. In Eq.~\ref{eq:full-objective}, the adaptation signal comes from the entropy-calibrated self-distillation objective in Eq.~\ref{eq:kgsd}, while Eq.~\ref{eq:retention} constrains the current policy against its own previous behavior. The replay-anchor construction and retention protocol are described in Appendix~\ref{sec:app_retention_protocol}.

\begingroup
\renewcommand{\subc}[1]{#1}
\begin{table*}[t]
	\centering
	\setlength{\abovecaptionskip}{2pt}
	\setlength{\belowcaptionskip}{2pt}
	\caption{Main continual learning results. Bold values indicate the best result within each stage-specific comparison group, and underlined denote the second-best. Prior Avg calculates both Acc and F1 scores. $\Delta$ Prior is relative to the base model.}
	\label{tab:main_cl_two_stage_compact}
	\scriptsize
	\setlength{\tabcolsep}{0.8pt}
	\renewcommand{\arraystretch}{0.92}
	
	\resizebox{\linewidth}{!}{%
\begin{tabular}{@{}>{\raggedright\arraybackslash}p{68pt}*{16}{C{\dimexpr(\textwidth-68pt-32\tabcolsep)/16\relax}}@{}}
		\toprule
		\multirow{3}{*}{Method}
		& \multicolumn{10}{c}{Prior Tasks}
		& \multicolumn{4}{c}{New Tasks}
		& \multicolumn{2}{c}{Overall} \\
		\cmidrule(r{4pt}){2-11}
		\cmidrule(l{4pt}r{4pt}){12-15}
		\cmidrule(l{4pt}){16-17}
		& \multicolumn{2}{c}{Modality}
		& \multicolumn{2}{c}{Anatomy}
		& \multicolumn{2}{c}{Disease}
		& \multicolumn{2}{c}{Lesion}
		& \multicolumn{2}{c}{Biological}
		& \multicolumn{2}{c}{Reasoning}
		& \multicolumn{2}{c}{Understanding}
		& \multirow{2}{*}{\shortstack{Prior\\Avg}}
		& \multirow{2}{*}{\shortstack{$\Delta$\\Prior}} \\
		\cmidrule(r{3pt}){2-3}
		\cmidrule(l{3pt}r{3pt}){4-5}
		\cmidrule(l{3pt}r{3pt}){6-7}
		\cmidrule(l{3pt}r{3pt}){8-9}
		\cmidrule(l{3pt}r{3pt}){10-11}
		\cmidrule(l{3pt}r{3pt}){12-13}
		\cmidrule(l{3pt}){14-15}
		& Acc & F1
		& Acc & F1
		& Acc & F1
		& Acc & F1
		& Acc & F1
		& Acc & F1
		& Acc & F1
		& & \\
		\midrule
		
		\rowcolor{modelbg}
		\multicolumn{17}{l}{\textit{QoQ-Med-7B}} \\
		
		\addlinespace[0.5pt]
		\multicolumn{17}{l}{\hspace{0.5em}\textit{Stage 1: after reasoning-task adaptation}} \\
		
		Base
		& \best{91.4} & \best{91.4}
		& 63.5 & 51.4
		& \second{66.8} & \best{70.3}
		& \second{36.3} & \second{43.2}
		& 50.0 & 56.0
		& 16.6 & 17.1
		& 19.2 & 18.1
		& 62.0 & \NA \\
		
		+ SFT
		& 90.2 & 90.1
		& 64.1 & 51.9
		& 65.2 & 68.8
		& 35.0 & 41.5
		& 51.2 & 56.4
		& \second{16.9} & 16.6
		& \NA & \NA
		& 61.4 & \drop{-0.6} \\
		
		+ DRPO
		& 90.8 & 90.7
		& \second{65.0} & \second{52.6}
		& 66.6 & 69.9
		& 35.2 & 41.9
		& \second{51.4} & \second{56.6}
		& 15.9 & 16.2
		& \NA & \NA
		& \second{62.1} & \gain{+0.1} \\
		
		+ SDFT
		& \second{91.0} & \second{91.1}
		& 63.7 & 51.6
		& 62.9 & 67.0
		& 32.4 & 39.0
		& 50.0 & 55.9
		& 15.9 & 15.1
		& \NA & \NA
		& 60.5 & \drop{-1.5} \\
		
		\rowcolor{oursbg}
		+ MedKgSD
		& 90.2 & 90.2
		& \best{68.4} & \best{55.5}
		& \best{69.5} & \second{70.2}
		& \best{45.5} & \best{47.7}
		& \best{59.8} & \best{60.2}
		& \best{19.3} & \best{19.1}
		& \NA & \NA
		& \best{65.7} & \best{\gain{+3.7}} \\
		
		\addlinespace[1pt]
		\multicolumn{17}{l}{\hspace{0.5em}\textit{Stage 2: after understanding-task adaptation}} \\
		
		Base
		& \best{91.4} & \best{91.4}
		& 63.5 & 51.4
		& \second{66.8} & \best{70.3}
		& \second{36.3} & \second{43.2}
		& 50.0 & 56.0
		& 16.6 & \second{17.1}
		& 19.2 & 18.1
		& \second{62.0} & \NA \\
		
		+ SFT
		& \subc{90.8} & \subc{\second{91.1}}
		& \subc{64.1} & \subc{52.0}
		& \subc{63.9} & \subc{66.9}
		& \subc{34.0} & \subc{40.6}
		& \subc{\second{52.5}} & \subc{\second{57.7}}
		& \subc{14.8} & \subc{14.5}
		& \subc{\second{19.8}} & \subc{18.0}
		& \subc{61.4} & \subc{\drop{-0.6}} \\
		
		+ DRPO
		& \subc{\second{91.2}} & \subc{\second{91.1}}
		& \subc{\second{64.8}} & \subc{\second{52.6}}
		& \subc{65.0} & \subc{68.5}
		& \subc{34.8} & \subc{41.8}
		& \subc{50.0} & \subc{55.6}
		& \subc{\second{17.6}} & \subc{\second{17.1}}
		& \subc{\best{20.7}} & \subc{\best{19.7}}
		& \subc{61.6} & \subc{\drop{-0.4}} \\
		
		+ SDFT
		& \subc{90.8} & \subc{90.7}
		& \subc{63.1} & \subc{51.2}
		& \subc{61.1} & \subc{65.6}
		& \subc{33.2} & \subc{41.2}
		& \subc{49.8} & \subc{55.7}
		& \subc{16.2} & \subc{15.6}
		& \subc{\second{19.8}} & \subc{18.5}
		& \subc{60.2} & \subc{\drop{-1.8}} \\
		
		\rowcolor{oursbg}
		+ MedKgSD
		& \subc{90.4} & \subc{90.5}
		& \subc{\best{68.6}} & \subc{\best{55.6}}
		& \subc{\best{69.5}} & \subc{\second{70.1}}
		& \subc{\best{45.1}} & \subc{\best{47.0}}
		& \subc{\best{61.9}} & \subc{\best{62.7}}
		& \subc{\best{20.3}} & \subc{\best{20.1}}
		& \subc{\best{20.7}} & \subc{\second{18.9}}
		& \subc{\best{66.1}} & \subc{\best{\gain{+4.1}}} \\
		
		\addlinespace[1pt]
		
		\rowcolor{modelbg}
		\multicolumn{17}{l}{\textit{MedVLThinker-3B}} \\
		
		\addlinespace[0.5pt]
		\multicolumn{17}{l}{\hspace{0.5em}\textit{Stage 1: after reasoning-task adaptation}} \\
		
		Base
		& 79.9 & 80.2
		& \second{60.5} & \second{49.0}
		& 60.0 & 60.0
		& \second{51.4} & \second{51.6}
		& 56.1 & 56.0
		& 15.9 & 15.4
		& 27.3 & 26.5
		& \second{60.5} & \NA \\
		
		+ SFT
		& 79.5 & 79.8
		& \second{61.1} & \second{49.2}
		& \second{60.4} & \second{60.5}
		& 50.0 & 50.3
		& \best{57.2} & \best{57.2}
		& 17.2 & 16.9
		& \NA & \NA
		& \second{60.5} & 0.0 \\
		
		+ DRPO
		& \second{80.3} & \second{80.6}
		& 60.0 & 48.6
		& \best{60.7} & \best{60.9}
		& 49.0 & 49.2
		& 54.5 & 54.5
		& \second{17.9} & \second{17.6}
		& \NA & \NA
		& 59.8 & \drop{-0.7} \\
		
		+ SDFT
		& \second{80.3} & \second{80.6}
		& 60.7 & \second{49.2}
		& 58.0 & 58.2
		& 51.2 & 51.3
		& 54.3 & 54.2
		& 17.2 & 16.6
		& \NA & \NA
		& 59.8 & \drop{-0.7} \\
		
		\rowcolor{oursbg}
		+ MedKgSD
		& \best{80.5} & \best{80.8}
		& \best{61.7} & \best{49.9}
		& 60.2 & 60.4
		& \best{52.1} & \best{52.4}
		& \second{56.6} & \second{56.6}
		& \best{18.6} & \best{18.2}
		& \NA & \NA
		& \best{61.1} & \best{\gain{+0.6}} \\
		
		\addlinespace[1pt]
		\multicolumn{17}{l}{\hspace{0.5em}\textit{Stage 2: after understanding-task adaptation}} \\
		
		Base
		& 79.9 & 80.2
		& \second{60.5} & \second{49.0}
		& \best{60.0} & \second{60.0}
		& \second{51.4} & \second{51.6}
		& 56.1 & 56.0
		& 15.9 & 15.4
		& 27.3 & \second{26.5}
		& \second{60.5} & \NA \\
		
		+ SFT
		& \subc{\second{80.9}} & \subc{\second{81.1}}
		& \subc{60.3} & \subc{\best{49.5}}
		& \subc{\second{58.6}} & \subc{58.8}
		& \subc{47.9} & \subc{48.0}
		& \subc{\second{56.4}} & \subc{\second{56.4}}
		& \subc{14.5} & \subc{13.7}
		& \subc{\second{29.1}} & \subc{\second{26.5}}
		& \subc{59.8} & \subc{\drop{-0.7}} \\
		
		+ DRPO
		& \subc{79.7} & \subc{80.0}
		& \subc{59.8} & \subc{48.6}
		& \subc{58.2} & \subc{58.4}
		& \subc{47.7} & \subc{47.5}
		& \subc{52.7} & \subc{52.7}
		& \subc{\second{21.4}} & \subc{\second{20.4}}
		& \subc{25.5} & \subc{23.8}
		& \subc{58.5} & \subc{\drop{-2.0}} \\
		
		+ SDFT
		& \subc{79.7} & \subc{80.0}
		& \subc{50.8} & \subc{41.0}
		& \subc{56.8} & \subc{56.9}
		& \subc{39.5} & \subc{38.7}
		& \subc{53.3} & \subc{53.4}
		& \subc{18.3} & \subc{18.1}
		& \subc{25.5} & \subc{25.0}
		& \subc{55.0} & \subc{\drop{-5.5}} \\
		
		\rowcolor{oursbg}
		+ MedKgSD
		& \subc{\best{82.6}} & \subc{\best{82.8}}
		& \subc{\best{61.3}} & \subc{48.2}
		& \subc{\best{60.0}} & \subc{\best{60.1}}
		& \subc{\best{51.6}} & \subc{\best{51.7}}
		& \subc{\best{58.0}} & \subc{\best{58.0}}
		& \subc{\best{22.1}} & \subc{\best{21.6}}
		& \subc{\best{31.5}} & \subc{\best{30.4}}
		& \subc{\best{61.4}} & \subc{\best{\gain{+0.9}}} \\
		
		\bottomrule
	\end{tabular}}
	\vspace{-10pt}
\end{table*}
\endgroup 

\section{Experiment}
\subsection{Experimental Setup}

\textbf{Benchmarks \& Models.}
We evaluate MedKgSD on two medical MLLM backbones, QoQ-Med-7B~\cite{QoQmed} and MedVLThinker-3B~\cite{medvlthinker}.
The continual-learning stream uses OmniMedVQA~\cite{omnimedvqa} to evaluate previously acquired medical capabilities across modality recognition, anatomy identification, disease diagnosis, lesion grading, and biological attribute recognition.
MedXpertQA-MM~\cite{medxpertqa} provides the incoming tasks, organized into two sequential stages of reasoning and understanding.
After each adaptation stage, we evaluate the resulting model on both prior and incoming tasks.

\textbf{Baselines.}
We compare MedKgSD with the base model and three representative post-training paradigms.
Supervised fine-tuning (SFT) directly optimizes the incoming-task demonstrations, RL-based optimization uses the corresponding medical reasoning baseline~\cite{QoQmed}, and self distillation fine-tuning (SDFT)~\cite{SDFT} learns from self-teacher supervision.

\textbf{Training Details.}
We train all methods with LoRA under the same two-stage continual-learning protocol.
MedKgSD generates on-policy student trajectories and re-scores them with same-backbone teachers conditioned on task-specific PrimeKG contexts.
We use one epoch per stage with at most 100 steps, a learning rate of $1\times10^{-6}$, LoRA rank 64, and bfloat16 precision.
Responses are sampled with temperature 1.0 and top-$p=0.95$, while evaluation uses greedy decoding.
All experiments run on 8 NVIDIA A800 GPUs, with additional details in Appendix~\ref{sec:app_implementation}.
\vspace{-5pt}
\subsection{Main Results}
We first analyze the main continual-learning results in Table~\ref{tab:main_cl_two_stage_compact} and derive three observations. (1) MedKgSD achieves the best adaptation-retention trade-off across both backbones. After the final adaptation stage, MedKgSD improves the prior-task average by 4.1\% on QoQ-Med-7B and by 0.9\% on MedVLThinker-3B, while SFT, reward-based optimization, and SDFT generally lead to prior-task degradation. (2) The gains are not obtained by self distillation alone. Standard SDFT reduces the prior-task average by 1.8\% on QoQ-Med-7B and by 5.5\% on MedVLThinker-3B after the second stage, suggesting that privileged trajectories without structured knowledge calibration can still overwrite previously acquired capabilities. (3) MedKgSD remains competitive on incoming tasks while improving retention. It obtains the best reasoning performance on both backbones after sequential adaptation, and achieves the strongest overall new-task performance on MedVLThinker-3B. These results indicate that KG-conditioned self-teacher induction provides useful adaptation signals, while prior-policy distillation prevents the new-task learning process from prior medical capabilities.

\begin{table*}[!t]
	\centering
	\setlength{\abovecaptionskip}{2pt}
	\setlength{\belowcaptionskip}{2pt}
	\caption{Ablation results at the final continual-learning stage.
		Std. OPSD denotes standard on-policy self distillation and Ret. denotes prior-policy distillation.
		Prior Avg averages Acc/F1 over prior tasks, while New Avg averages accuracy over new tasks. Underst. denotes Understanding; $\Delta$ Prior is relative to the base model.}
	\label{tab:ablation}
	\scriptsize
	\setlength{\tabcolsep}{0.5pt}
	\renewcommand{\arraystretch}{0.92}
	
	\resizebox{\linewidth}{!}{%
\begin{tabular}{@{}>{\raggedright\arraybackslash}p{72pt}*{17}{C{\dimexpr(\textwidth-72pt-34\tabcolsep)/17\relax}}@{}}
		\toprule
		\multirow{3}{*}{Variant}
		& \multicolumn{10}{c}{Prior Tasks}
		& \multicolumn{4}{c}{New Tasks}
		& \multicolumn{3}{c}{Overall} \\
		\cmidrule(lr){2-11}
		\cmidrule(lr){12-15}
		\cmidrule(l){16-18}
		& \multicolumn{2}{c}{Modality}
		& \multicolumn{2}{c}{Anatomy}
		& \multicolumn{2}{c}{Disease}
		& \multicolumn{2}{c}{Lesion}
		& \multicolumn{2}{c}{Biological}
		& \multicolumn{2}{c}{Reasoning}
		& \multicolumn{2}{c}{Understanding}
		& \multirow{2}{*}{\shortstack{Prior\\Avg}}
		& \multirow{2}{*}{\shortstack{New\\Avg}}
		& \multirow{2}{*}{\shortstack{$\Delta$\\Prior}} \\
		\cmidrule(lr){2-3}
		\cmidrule(lr){4-5}
		\cmidrule(lr){6-7}
		\cmidrule(lr){8-9}
		\cmidrule(lr){10-11}
		\cmidrule(lr){12-13}
		\cmidrule(lr){14-15}
		& Acc & F1
		& Acc & F1
		& Acc & F1
		& Acc & F1
		& Acc & F1
		& Acc & F1
		& Acc & F1
		& & & \\
		\midrule
		
		Base Model
		& \best{91.4} & \best{91.4}
		& 63.5 & 51.4
		& 66.8 & \best{70.3}
		& 36.3 & 43.2
		& 50.0 & 56.0
		& 16.6 & 17.1
		& 19.2 & 18.1
		& 62.0 & 17.9 & \NA \\
		
		Std. OPSD
		& 90.0 & 90.8
		& 62.7 & 50.3
		& 63.1 & 65.7
		& 35.4 & 42.2
		& 54.2 & 59.5
		& 16.9 & 17.1
		& 20.5 & 18.4
		& 61.4 & 18.7 & \drop{-0.6} \\
		
		Std. OPSD w/ Ret.
		& 90.6 & 90.8
		& 63.2 & 51.1
		& 64.4 & 67.1
		& 36.2 & 43.0
		& 54.8 & 60.3
		& 16.8 & 17.0
		& 20.2 & 18.2
		& 62.2 & 18.5 & \gain{+0.2} \\	
		
		MedKgSD w/ KG
		& 90.4 & 90.3
		& 65.1 & 54.5
		& 64.6 & 67.3
		& 39.2 & 46.4
		& 54.1 & 58.2
		& \second{18.6} & \second{18.7}
		& 19.9 & 18.1
		& 63.0 & 19.2 & \gain{+1.0} \\
		
		MedKgSD w/ TSE
		& \second{91.0} & \second{90.9}
		& \second{67.9} & \second{55.1}
		& \second{68.4} & 69.5
		& \best{45.8} & \best{47.6}
		& \second{60.3} & \second{61.4}
		& \second{18.6} & 18.4
		& \best{21.6} & \best{19.8}
		& \second{65.8} & \second{20.1} & \second{\gain{+3.8}} \\
		
		\rowcolor{oursbg}
		\textbf{MedKgSD w/ Ret.}
		& 90.4 & 90.5
		& \best{68.6} & \best{55.6}
		& \best{69.5} & \second{70.1}
		& \second{45.1} & \second{47.0}
		& \best{61.9} & \best{62.7}
		& \best{20.3} & \best{20.1}
		& \second{20.7} & \second{18.9}
		& \best{66.1} & \best{20.5} & \best{\gain{+4.1}} \\
		
		\bottomrule
	\end{tabular}}

\end{table*}

\begin{figure*}[!t]
	\centering 
	\includegraphics[width=\textwidth]{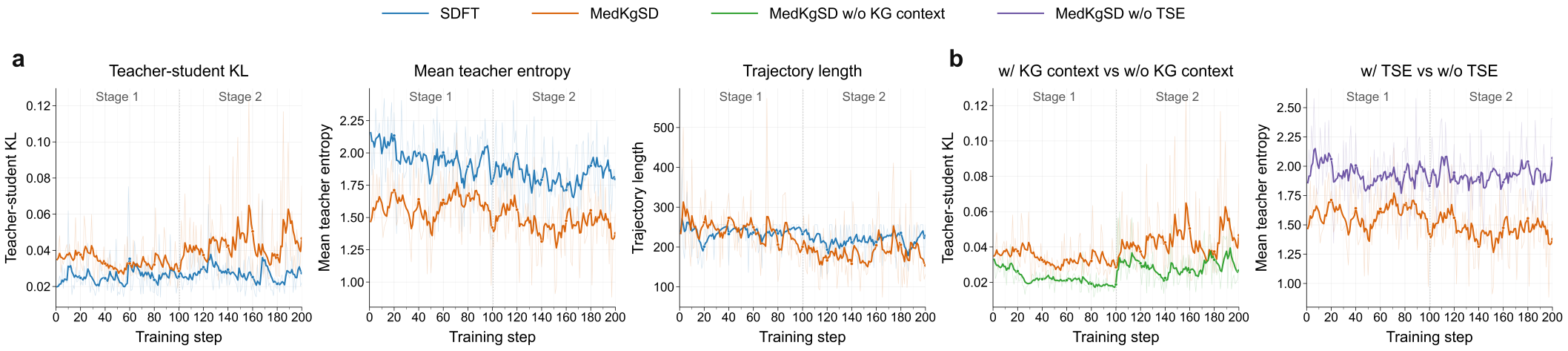}
	\caption{Training-dynamics analysis of MedKgSD. (a) Comparison between SDFT and MedKgSD on teacher-student KL, mean teacher entropy, and generated trajectory length across two continual-learning stages. (b) Component-level dynamics of MedKgSD, comparing models with and without KG context, and with and without TSE calibration. The vertical dashed line separates Stage 1 and Stage 2. Light curves show per-step values, and solid curves show smoothed trends.}       
	\label{fig:training_dynamics} 
	\vspace{-5pt}      
\end{figure*}

\subsection{Ablation Study}

As shown in Table~\ref{tab:ablation}, we evaluate each component by progressively adding OPSD, KG-conditioned teacher context, TSE calibration, and prior-policy retention. Standard OPSD alone brings limited benefit, indicating that self-distillation without structured medical context can still provide weak teacher guidance. Adding KG context improves the adaptation-retention trade-off by grounding the self-teacher in biomedical concept relations. TSE further strengthens this effect by selecting more reliable KG-conditioned teacher states according to teacher-policy uncertainty, while prior-policy retention stabilizes continual learning by preserving previous-task behavior. The full MedKgSD achieves the strongest overall performance, showing that these components are complementary rather than redundant.
\vspace{-10pt}
\subsection{Analysis}
\label{sec:controlled_analysis}

\noindent\textbf{Training Dynamics}
As shown in Fig.~\ref{fig:training_dynamics}, we further analyze the training dynamics of MedKgSD.
Fig.~\ref{fig:training_dynamics} a Compared with SDFT, MedKgSD maintains a consistently lower teacher entropy while producing a larger teacher-student KL. 
This indicates that the KG-conditioned teacher provides a more decisive supervision signal that remains different from the current student policy, rather than collapsing to weak self-imitation. 
Meanwhile, the trajectory length of MedKgSD stays in a similar range to SDFT, suggesting that the gain is not simply caused by longer responses. 
Fig.~\ref{fig:training_dynamics} b further clarify the roles of KG context and TSE. 
Removing KG context substantially reduces the teacher-student KL, while removing TSE consistently increases teacher entropy, indicating that structured biomedical context strengthens task-specific guidance and entropy calibration improves the reliability of KG-conditioned teacher states.
Together, these dynamics support that KG context strengthens the teacher signal, while TSE improves its reliability during continual adaptation.

\noindent\textbf{Relational knowledge contributes beyond additional context.}
Table~\ref{tab:matched_kg_controls} compares teacher-side knowledge conditions after Stage 2. Retrieved text improves Prior Avg from 62.2\% to 63.3\%, whereas KG conditioning reaches 66.1. Relative to entities alone, KG relations add 1.5\% in Prior Avg and 1.2\% in reasoning accuracy. Verbalizing the triples retains much of the benefit, reaching 65.0\% in Prior Avg, but remains 1.1 points below the original KG condition. Rewiring the edges reduces Prior Avg to 61.7\%, below the no-context condition. This pattern supports the importance of relational content and correct connections, with a smaller additional benefit from the original KG representation. The advantage is task-dependent: modality accuracy varies little, and the entity-only condition achieves slightly higher understanding accuracy than KG.

\begin{figure}[!t]
	\centering
	\includegraphics[width=\textwidth]{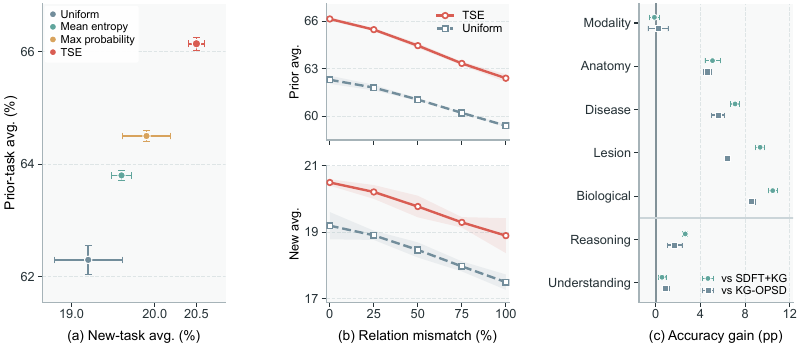}
	\caption{Controlled analyses on QoQ-Med-7B. (a) Calibration-policy comparison. (b) Sensitivity to relation mismatch. (c) Task-wise accuracy gains of TSE over SDFT+KG and KG-OPSD. Error bars and bands show standard deviations over three seeds.}
	\label{fig:controlled_analysis}
\end{figure}

\noindent\textbf{Calibration improves the adaptation-retention trade-off.}
Fig.~\ref{fig:controlled_analysis} a compares policies for weighting KG-conditioned teachers. TSE reaches 66.14\% in Prior Avg and 20.50\% in new-task average accuracy, exceeding mean-entropy weightingand maximum-probability weighting. Thus, the observed benefit is not reproduced by either confidence summary alone. Fig.~\ref{fig:controlled_analysis} c further shows that the largest accuracy gains over SDFT+KG and KG-OPSD occur on anatomy, disease, lesion, and biological-attribute tasks. Modality recognition shows little gain, indicating that KG-conditioned calibration is useful on tasks requiring biomedical distinctions rather than on every visual decision.

\noindent\textbf{Calibration does not eliminate sensitivity to incorrect relations.}
In Fig.~\ref{fig:controlled_analysis}(b), increasing the relation mismatch ratio from 0\% to 100\% reduces TSE's Prior Avg from 66.14\% to 62.40\% and the new-task average accuracy from 20.50\% to 18.90\%, showing that corrupted biomedical relations weaken both retention and adaptation. Despite this degradation, TSE remains consistently stronger than uniform weighting across all tested mismatch levels. At 100\% mismatch, uniform weighting reaches only 59.40\% Prior Avg and 17.50\% new-task accuracy, while TSE retains advantages of 3.00\% and 1.40\%, respectively. These results indicate that accurate knowledge construction and entropy-based calibration play complementary roles, with TSE partially mitigating the effect of imperfect KG contexts.

\begin{table}[!t]
	\centering
	\caption{Effect of teacher-side knowledge context on QoQ-Med-7B after Stage 2. Prior Avg averages Acc and F1 over prior tasks; $\Delta$ Prior is relative to the base model.}
	\label{tab:matched_kg_controls}
	\scriptsize
	\setlength{\tabcolsep}{0.8pt}
	\renewcommand{\arraystretch}{1.18}
	\resizebox{\linewidth}{!}{%
\begin{tabular}{@{}p{78pt}*{16}{C{\dimexpr(\textwidth-78pt-30\tabcolsep-4pt)/16\relax}}@{}}
		\toprule
		\multirow{3}{*}{\makecell[l]{Teacher context}}
		& \multicolumn{10}{c}{Prior Tasks} & \multicolumn{4}{c}{New Tasks} & \multicolumn{2}{c}{Overall} \\
		\cmidrule(lr){2-11}\cmidrule(lr){12-15}\cmidrule(lr){16-17}
		& \multicolumn{2}{c}{Modality} & \multicolumn{2}{c}{Anatomy}
		& \multicolumn{2}{c}{Disease} & \multicolumn{2}{c}{Lesion}
		& \multicolumn{2}{c}{Biological} & \multicolumn{2}{c}{Reasoning}
		& \multicolumn{2}{c}{Understanding}
		& \multirow{2}{*}{\shortstack{Prior\\Avg}}
		& \multirow{2}{*}{\shortstack{$\Delta$\\Prior}} \\
		\cmidrule(lr){2-3}\cmidrule(lr){4-5}\cmidrule(lr){6-7}
		\cmidrule(lr){8-9}\cmidrule(lr){10-11}
		\cmidrule(lr){12-13}\cmidrule(lr){14-15}
		& Acc & F1 & Acc & F1 & Acc & F1 & Acc & F1 & Acc & F1
		& Acc & F1 & Acc & F1 & & \\
		\midrule
		
		None
		& 90.6 & 90.8
		& 63.2 & 51.1
		& 64.4 & 67.1
		& 36.2 & 43.0
		& 54.8 & 60.3
		& 16.8 & 17.0
		& 20.2 & 18.2
		& 62.2 & +0.2 \\
		
		Retrieved text
		& 90.6 & 90.6
		& 65.0 & 52.2
		& 65.8 & 68.1
		& 39.1 & 43.9
		& 56.8 & 61.0
		& 18.4 & 18.1
		& 20.5 & 18.8
		& 63.3 & +1.3 \\
		
		\midrule
		KG
		& 90.4 & 90.5
		& 68.6 & 55.6
		& 69.5 & 70.1
		& 45.1 & 47.0
		& 61.9 & 62.7
		& 20.3 & 20.1
		& 20.7 & 18.9
		& 66.1 & +4.1 \\
		
		\hspace{0.8em}Entities only
		& 90.5 & 90.7
		& 66.9 & 53.7
		& 67.3 & 69.1
		& 42.2 & 45.4
		& 58.7 & 61.6
		& 19.1 & 18.8
		& 21.0 & 19.0
		& 64.6 & +2.6 \\
		
		\hspace{0.8em}Verbalized triples
		& 90.6 & 90.5
		& 66.8 & 54.7
		& 68.2 & 69.0
		& 42.4 & 46.2
		& 60.1 & 61.6
		& 19.7 & 19.5
		& 20.4 & 18.7
		& 65.0 & +3.0 \\
		
		\hspace{0.8em}Rewired edges
		& 90.7 & 91.0
		& 62.5 & 50.7
		& 63.6 & 66.7
		& 34.7 & 42.2
		& 54.7 & 60.4
		& 17.4 & 17.2
		& 19.4 & 18.0
		& 61.7 & -0.3 \\
		
		\bottomrule
	\end{tabular}}
	\vspace{-8pt}
\end{table}

\section{Conclusion}
We propose MedKgSD, a knowledge-guided on-policy self distillation framework for medical MLLMs continual learning.
Our central idea is to use biomedical knowledge graphs as structured privileged context for inducing a same-backbone self-teacher, allowing external medical priors to be converted into dense token-level supervision on student-generated trajectories.
This formulation provides a reward-free and external-teacher-free pathway for continual adaptation, while prior-policy distillation constrains harmful policy drift and helps preserve previously acquired medical capabilities.
Across two medical MLLM backbones, MedKgSD consistently improves the adaptation-retention trade-off over supervised fine-tuning, RL-based post-training, and standard self distillation.
Further analyses show that structured KG context provides stronger teacher guidance, while TSE and prior-policy retention improve supervision reliability and stabilize continual adaptation.
Future work may extend this framework to broader clinical modalities, more heterogeneous knowledge sources, and dynamically updated biomedical knowledge graphs.

\subsection*{AI use statement}

We used generative AI tools to assist with language polishing and manuscript writing. The authors reviewed and revised the AI-assisted text and take full responsibility for the final content, accuracy, and claims of this paper.

\subsection*{Reproducibility statement}

The main paper specifies the knowledge-conditioned teacher construction, token-selective entropy calibration, and continual self-distillation objective. Appendix~\ref{sec:app_implementation} describes the data sources, task order, training and evaluation procedures, hardware, and optimization settings, with hyperparameters summarized in Table~\ref{tab:experiment_details}. Appendix~\ref{sec:app_retention_protocol} details the replay-anchor source, buffer size, sampling procedure, and prior-policy distillation objective, including the exclusion of held-out evaluation data. Appendix~\ref{sec:app_kg_construction} describes PrimeKG concept selection, the four teacher-side context views, and serialization limits; Appendix~\ref{sec:app_prompt_templates} provides the student, teacher, and KG prompt templates. Additional results, training-time measurements, retention-coefficient sensitivity, and stage-wise continual-learning diagnostics are provided in Appendix~\ref{sec:app_further_analysis}. We also provide the source code and experiment configurations to facilitate reproducibility.

\clearpage
\appendix
\raggedbottom
\makeatletter\setlength{\@fptop}{0pt}\makeatother

\makeatletter
\let\medkgsd@addcontentsline\addcontentsline
\renewcommand{\addcontentsline}[3]{%
  \def\medkgsd@target{#1}\def\medkgsd@toc{toc}%
  \ifx\medkgsd@target\medkgsd@toc
    \medkgsd@addcontentsline{atoc}{#2}{#3}%
  \else
    \medkgsd@addcontentsline{#1}{#2}{#3}%
  \fi}
\section*{Appendix Contents}
\begingroup
\setcounter{tocdepth}{2}
\@starttoc{atoc}
\endgroup
\makeatother
\clearpage
\section{Implementation Details}
\label{sec:app_implementation}

\subsection{Data Details}
\label{sec:app_implementation_details}

The continual-learning stream separates the prior-task evaluation suite from the incoming adaptation tasks. The two data sources have the following roles.
\begin{itemize}[leftmargin=10pt,labelindent=0pt,itemindent=0pt]
    \item \textbf{OmniMedVQA}~\citep{omnimedvqa} provides the prior-task evaluation suite. We evaluate modality recognition, anatomy identification, disease diagnosis, lesion grading, and biological attribute recognition to measure how adaptation changes existing medical visual question-answering capabilities. These tasks are evaluation-only: their examples are excluded from adaptation, replay, and KG context construction.

    \item \textbf{MedXpertQA-MM}~\citep{medxpertqa} supplies the incoming medical VQA tasks. We first adapt to the reasoning subset and then to the understanding subset. Training examples from the completed reasoning stage provide replay anchors for the understanding stage; held-out evaluation examples are excluded from replay and KG construction.
\end{itemize}

\subsection{Training and Evaluation Details}
\paragraph{Training setup.}
We implement MedKgSD in PyTorch on a single node with eight NVIDIA A800 GPUs (80GB each). Training uses LoRA adapters, DeepSpeed ZeRO-3, bfloat16 precision, and AdamW, without weight quantization. The student receives the original medical VQA input. KG contexts condition only the same-backbone teacher policies during training and are absent from the student input at inference.

\paragraph{On-policy optimization.}
At each training step, the current student policy first samples an on-policy response from the student prompt. 
The same generated trajectory is then re-scored by same-backbone teacher policies conditioned on KG-derived contexts. 
Teacher distributions are mixed with token-selective entropy calibration, so lower-uncertainty teacher states contribute more reliable token-level supervision. 
The student is optimized on its own generated tokens using the KG-conditioned self distillation loss. 
For continual retention, replay anchors from completed incoming adaptation tasks are additionally constrained by prior-policy distillation, which penalizes harmful drift from the stage-start policy. 
All student rollouts are used for training; we do not filter trajectories by answer correctness.

\paragraph{Hyperparameters.}
Table~\ref{tab:experiment_details} summarizes the shared configuration across backbones and method variants. 
Unless otherwise stated, we use one optimization epoch per stage, a fixed maximum number of training steps per stage, sampling temperature 1.0, and nucleus sampling with top-$p=0.95$ for on-policy trajectory generation. 
The same evaluation protocol is used for all compared methods.

\paragraph{Evaluation.}
After each adaptation stage, we evaluate the resulting checkpoint on all prior OmniMedVQA tasks and on the current MedXpertQA-MM task. 
We report accuracy and macro-F1 for individual tasks, together with prior-task average, new-task average, and the change in prior-task performance relative to the base checkpoint. 
For multiple-choice outputs, predictions are normalized to the option label before scoring. 
Evaluation uses greedy decoding to avoid introducing sampling variance into the continual-learning matrix.

\begin{table*}[t]
	\centering
	\footnotesize
	\setlength{\tabcolsep}{4pt}
	\renewcommand{\arraystretch}{1.08}
	\begin{tabularx}{0.82\textwidth}{@{}*{2}{>{\centering\arraybackslash}X}@{}}
		\toprule
		\textbf{Hyperparameter} & \textbf{Value} \\
		\midrule
		\multicolumn{2}{@{}l}{\textit{Task stream and hardware}} \\
		Backbones & QoQ-Med-7B; MedVLThinker-3B \\
		Prior-task evaluation stream & OmniMedVQA modality, anatomy, disease, lesion, and biological-attribute tasks \\
		Incoming continual tasks & MedXpertQA-MM Reasoning $\rightarrow$ MedXpertQA-MM Understanding \\
		Continual stages & 2 \\
		GPU & 8$\times$NVIDIA A800 (80GB) \\
		\midrule
		\multicolumn{2}{@{}l}{\textit{Optimization}} \\
		Distributed training & DeepSpeed-Zero3 with LoRA adapters \\
		Precision & bfloat16 \\
		Quantization & None \\
		Optimizer & AdamW \\
		Learning rate & $1\times10^{-6}$ \\
		Weight decay & 0.01 \\
		Optimization epochs per stage & 1 \\
		Max steps per stage & 100 \\
		Per-rank train batch size & 2 \\
		Training temperature & 1.0 \\
		Training top-$p$ & 0.95 \\
		Max training response length & 4096 tokens \\
		Evaluation decoding & Greedy \\
		Max evaluation response length & 8192 tokens \\
		\midrule
		\multicolumn{2}{@{}l}{\textit{LoRA adapter}} \\
		LoRA rank & 64 \\
		LoRA $\alpha$ & 128 \\
		LoRA dropout & 0.05 \\
		LoRA target modules & \texttt{q\_proj}, \texttt{k\_proj}, \texttt{v\_proj}, \texttt{o\_proj}, \texttt{gate\_proj}, \texttt{up\_proj}, \texttt{down\_proj} \\
		\bottomrule
	\end{tabularx}
	\caption{Experiment details for MedKgSD. The table reports the shared training protocol unless otherwise stated. KG contexts are used only to induce teacher-side policies during training.}
	\label{tab:experiment_details}
\end{table*}

\subsection{Retention Protocol and Replay Anchors}
\label{sec:app_retention_protocol}

We separate the retention protocol from the prior-task evaluation suite to avoid train--test contamination. OmniMedVQA is used only for prior-task evaluation in our two-stage stream. Each prior task is marked as evaluation-only and has no adaptation split in the continual-learning stream. These examples are therefore not treated as trainable stages and are never inserted into the replay memory. The incoming MedXpertQA-MM tasks provide the only training samples for adaptation and replay.

Replay memory is populated only after an incoming task has been completed. Before the first adaptation stage, the replay buffer is empty, so the retention term is inactive. After the MedXpertQA-MM reasoning stage, the buffer stores a deterministic bounded subset of reasoning training samples, using the fixed seed and the same replay implementation for all retention-enabled variants. During the subsequent understanding stage, replay anchors are sampled uniformly from this buffer. In our default setting, the buffer stores at most 256 samples per completed task and draws a replay mini-batch of 8 anchors when the retention term is evaluated. Held-out evaluation examples from MedXpertQA-MM and all OmniMedVQA prior-task examples are excluded from replay.

The retention loss is policy distillation, not supervised replay. For each replay anchor, the current student first samples an on-policy trajectory. We then evaluate both the current policy and the frozen stage-start prior policy on the same generated tokens and minimize the masked forward KL, \(\mathrm{KL}(\pi_{\theta_t}\|\pi_{\theta_{t-1}})\), over the generated response positions. This computation does not use gold answer labels, answer correctness, KG context, or an external teacher. The gold label may be present in the dataset schema for evaluation, but it is not read by the retention objective.

The same replay protocol is used by all retention-enabled variants. Variants without retention disable both replay sampling and the prior-policy KL term. Thus baselines or ablations that do not include retention are not given hidden replay supervision, while retention-enabled ablations use the same anchor source, sampling seed, buffer size, replay batch size, and prior-policy objective.

\FloatBarrier
\section{Additional Analysis}
\label{sec:app_further_analysis}

We report final-stage results, training cost, retention sensitivity, and diagnostics derived from the stage-wise evaluation matrix. We also examine how changes in answer correctness relate to reasoning-trace length.

\subsection{Expanded Main Results by Backbone}
\label{sec:app_expanded_main_results}

Table~\ref{tab:expanded_main_stage2} expands Table~\ref{tab:main_cl_two_stage_compact} by separating the two backbones within a single appendix table. To keep the appendix view compact, we report only the final Stage~2 checkpoint after understanding-task adaptation. The layout follows the main table and adds standard OPSD and SDFT with demonstration-enriched trajectories to make the comparison set explicit.

\begin{table*}[!t]
	\centering
	\caption{Expanded final-stage continual-learning results by backbone. The table follows the main result layout but reports only the Stage~2 checkpoint after understanding-task adaptation. Underst. denotes Understanding; $\Delta$ Prior is relative to the base model.}
	\label{tab:expanded_main_stage2}
	\scriptsize
	\setlength{\tabcolsep}{0.8pt}
	\renewcommand{\arraystretch}{0.92}
	\begin{tabular}{@{}>{\raggedright\arraybackslash}p{42pt}>{\raggedright\arraybackslash}p{48pt}*{16}{C{\dimexpr(\textwidth-90pt-34\tabcolsep)/16\relax}}@{}}
			\toprule
			\multirow{3}{*}{Backbone}
			& \multirow{3}{*}{Method}
			& \multicolumn{10}{c}{Prior Tasks}
			& \multicolumn{4}{c}{New Tasks}
			& \multicolumn{2}{c}{Overall} \\
			\cmidrule(r{4pt}){3-12}
			\cmidrule(l{4pt}r{4pt}){13-16}
			\cmidrule(l{4pt}){17-18}
			& & \multicolumn{2}{c}{Modality}
			& \multicolumn{2}{c}{Anatomy}
			& \multicolumn{2}{c}{Disease}
			& \multicolumn{2}{c}{Lesion}
			& \multicolumn{2}{c}{Biological}
			& \multicolumn{2}{c}{Reasoning}
			& \multicolumn{2}{c}{Underst.}
			& \multirow{2}{*}{\shortstack{Prior\\Avg}}
			& \multirow{2}{*}{\shortstack{$\Delta$\\Prior}} \\
			\cmidrule(r{3pt}){3-4}
			\cmidrule(l{3pt}r{3pt}){5-6}
			\cmidrule(l{3pt}r{3pt}){7-8}
			\cmidrule(l{3pt}r{3pt}){9-10}
			\cmidrule(l{3pt}r{3pt}){11-12}
			\cmidrule(l{3pt}r{3pt}){13-14}
			\cmidrule(l{3pt}){15-16}
			& & Acc & F1 & Acc & F1 & Acc & F1 & Acc & F1 & Acc & F1
			& Acc & F1 & Acc & F1 & & \\
			\midrule
			\multirow{7}{42pt}{\shortstack[l]{QoQ-Med\\-7B}}
			& Base
			& \best{91.4} & \best{91.4}
			& 63.5 & 51.4
			& \second{66.8} & \best{70.3}
			& \second{36.3} & \second{43.2}
			& 50.0 & 56.0
			& 16.6 & \second{17.1}
			& 19.2 & 18.1
			& \second{62.0} & \NA \\
			& + SFT
			& 90.8 & \second{91.1}
			& 64.1 & 52.0
			& 63.9 & 66.9
			& 34.0 & 40.6
			& 52.5 & 57.7
			& 14.8 & 14.5
			& 19.8 & 18.0
			& 61.4 & \drop{-0.6} \\
			& + DRPO
			& \second{91.2} & \second{91.1}
			& \second{64.8} & \second{52.6}
			& 65.0 & 68.5
			& 34.8 & 41.8
			& 50.0 & 55.6
			& 17.6 & 17.1
			& \second{20.7} & \second{19.7}
			& 61.6 & \drop{-0.4} \\
			& + SDFT
			& 90.8 & 90.7
			& 63.1 & 51.2
			& 61.1 & 65.6
			& 33.2 & 41.2
			& 49.8 & 55.7
			& 16.2 & 15.6
			& 19.8 & 18.5
			& 60.2 & \drop{-1.8} \\
			& + Std. OPSD
			& 90.0 & 90.8
			& 62.7 & 50.3
			& 63.1 & 65.7
			& 35.4 & 42.2
			& \second{54.2} & \second{59.5}
			& 16.9 & 17.1
			& 20.5 & 18.4
			& 61.4 & \drop{-0.6} \\
			& + SDFT+demo
			& 89.8 & 90.0
			& 62.4 & 50.7
			& 61.5 & 65.9
			& 32.8 & 40.7
			& 50.3 & 55.9
			& \best{23.2} & \best{22.8}
			& \best{24.6} & \best{23.1}
			& 60.0 & \drop{-2.0} \\
			\rowcolor{oursbg}
			& + MedKgSD
			& 90.4 & 90.5
			& \best{68.6} & \best{55.6}
			& \best{69.5} & \second{70.1}
			& \best{45.1} & \best{47.0}
			& \best{61.9} & \best{62.7}
			& \second{20.3} & \second{20.1}
			& \second{20.7} & 18.9
			& \best{66.1} & \best{\gain{+4.1}} \\
			\midrule
			\multirow{7}{42pt}{\shortstack[l]{MedVL-\\Thinker-3B}}
			& Base
			& 79.9 & 80.2
			& \second{60.5} & 49.0
			& \best{60.0} & \second{60.0}
			& \second{51.4} & \second{51.6}
			& 56.1 & 56.0
			& 15.9 & 15.4
			& 27.3 & 26.5
			& \second{60.5} & \NA \\
			& + SFT
			& \second{80.9} & \second{81.1}
			& 60.3 & \best{49.5}
			& \second{58.6} & 58.8
			& 47.9 & 48.0
			& 56.4 & \second{56.4}
			& 14.5 & 13.7
			& 29.1 & 26.5
			& 59.8 & \drop{-0.7} \\
			& + DAPO
			& 79.7 & 80.0
			& 59.8 & 48.6
			& 58.2 & 58.4
			& 47.7 & 47.5
			& 52.7 & 52.7
			& 21.4 & 20.4
			& 25.5 & 23.8
			& 58.5 & \drop{-2.0} \\
			& + SDFT
			& 79.7 & 80.0
			& 50.8 & 41.0
			& 56.8 & 56.9
			& 39.5 & 38.7
			& 53.3 & 53.4
			& 18.3 & 18.1
			& 25.5 & 25.0
			& 55.0 & \drop{-5.5} \\
			& + Std. OPSD
			& 80.1 & 80.4
			& 60.4 & \second{49.1}
			& 59.2 & 59.4
			& 50.4 & 50.5
			& 56.2 & 56.2
			& 17.5 & 16.8
			& 28.7 & 26.2
			& 60.2 & \drop{-0.3} \\
			& + SDFT+demo
			& 79.4 & 79.7
			& 52.0 & 42.5
			& 57.2 & 57.4
			& 41.0 & 40.2
			& \second{56.7} & 56.2
			& \second{21.6} & \second{20.9}
			& \best{33.4} & \best{31.6}
			& 56.2 & \drop{-4.3} \\
			\rowcolor{oursbg}
			& + MedKgSD
			& \best{82.6} & \best{82.8}
			& \best{61.3} & 48.2
			& \best{60.0} & \best{60.1}
			& \best{51.6} & \best{51.7}
			& \best{58.0} & \best{58.0}
			& \best{22.1} & \best{21.6}
			& \second{31.5} & \second{30.4}
			& \best{61.4} & \best{\gain{+0.9}} \\
			\bottomrule
		\end{tabular}
\end{table*}

\subsection{Training-Time Analysis}
\label{sec:app_training_time}

Table~\ref{tab:qoq_training_time} reports the QoQ-Med training time for each method. We estimate per-step wall-clock time from consecutive training telemetry records. Because several runs were resumed, total time is computed as the sum of valid adjacent step intervals within each stage rather than as the difference between the first and last timestamps. Intervals longer than 300 seconds are excluded as run-boundary gaps; no valid within-run intervals are removed by this threshold. These measurements are coarse step-level diagnostics: the logs do not decompose rollout generation, teacher forward passes, retention evaluation, and optimizer updates.

\begin{table}[!t]
	\centering
	\caption{Logged training time on QoQ-Med. Per-step time is measured in seconds from adjacent training-metric records, and total time is the summed valid wall-clock interval in minutes. Stage 1 corresponds to reasoning-task adaptation and Stage 2 to understanding-task adaptation. The table reports coarse step-level timing rather than component-level profiling.}
	\label{tab:qoq_training_time}
	\footnotesize
	\setlength{\tabcolsep}{4pt} 
	\renewcommand{\arraystretch}{1.5}
	\begin{tabular}{l *{6}{c}}
		\toprule
		\multirow{2}{*}{Method}
		& \multicolumn{2}{c}{Stage 1}
		& \multicolumn{2}{c}{Stage 2}
		& \multicolumn{2}{c}{Overall} \\
		\cmidrule(lr){2-3}
		\cmidrule(lr){4-5}
		\cmidrule(l){6-7}
		& \shortstack{s/step}
		& \shortstack{Total\\min}
		& \shortstack{s/step}
		& \shortstack{Total\\min}
		& \shortstack{Avg.\\s/step}
		& \shortstack{Total\\min} \\
		\midrule
		SFT & 2.0 & 6.5 & 3.3 & 9.3 & 2.6 & 15.8\\
		Std. OPSD & 21.3 & 37.7 & 20.6 & 33.9 & 21.0 & 71.6\\
		DRPO & 32.2 & 53.2 & 38.1 & 62.9 & 35.2 & 116.1\\
		SDFT & 56.1 & 92.5 & 73.1 & 120.6 & 64.6 & 213.1\\
		MedKgSD & 51.9 & 85.6 & 65.2 & 107.6 & 58.6 & 193.2\\
		\bottomrule
	\end{tabular}
\end{table}

\begin{figure*}[!t]
	\centering
	\includegraphics[width=0.78\textwidth]{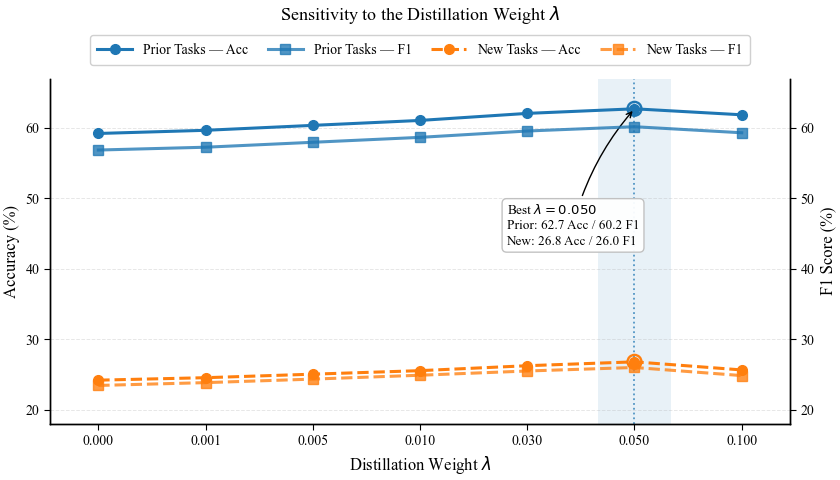}
	\caption{Sensitivity to the prior-policy retention coefficient \(\lambda\). The sweep reports prior-task and new-task accuracy/F1 under different retention strengths. A moderate retention weight gives the best adaptation-retention balance, while too little retention weakens prior-task preservation and too much retention slightly suppresses both prior-task and new-task performance.}
	\label{fig:retention_lambda_sensitivity}
\end{figure*}

\subsection{Retention-Coefficient Sensitivity}
\label{sec:app_retention_sensitivity}

We further examine the coefficient \(\lambda\) in Eq.~\ref{eq:full-objective}, which controls the strength of prior-policy distillation. As shown in Fig.~\ref{fig:retention_lambda_sensitivity}, increasing \(\lambda\) from zero to a moderate value improves both prior-task and new-task performance, suggesting that a mild retention constraint can stabilize continual adaptation without preventing the model from absorbing KG-conditioned teacher signals. The best trade-off appears at \(\lambda=0.05\), where the model obtains 62.7 prior-task accuracy, 60.2 prior-task F1, 26.8 new-task accuracy, and 26.0 new-task F1. Increasing the coefficient further to 0.1 slightly reduces all four metrics, indicating that overly strong retention can constrain the update and does not provide additional preservation benefit. We therefore use \(\lambda=0.05\) in the main experiments.

\begin{table*}[!t]
	\centering
	\caption{Derived continual-learning diagnostics from the main stage-wise evaluation matrix. Prior BWT is the final prior-task change relative to the base model. Old-task BWT and average forgetting are computed over prior tasks and the reasoning task after the final understanding-stage update. AIA denotes average incremental accuracy over the two adaptation stages. Higher is better except for average forgetting.}
	\label{tab:derived_cl_metrics}
	\footnotesize
	\setlength{\tabcolsep}{2pt}
	\renewcommand{\arraystretch}{1.05}
	\begin{tabular}{ll*{6}{C{1.50cm}}}
		\toprule
		Backbone & Method
		& \shortstack{Prior\\BWT}
		& \shortstack{Old-task\\BWT}
		& \shortstack{Avg.\\Forgetting}
		& \shortstack{Reasoning\\$\Delta$}
		& AIA
		& \shortstack{Final Seen\\Avg.} \\
		\midrule
		\multirow{4}{*}{QoQ-Med-7B}
		& SFT & -0.6 & -0.9 & 1.4 & -2.1 & 51.3 & 48.6 \\
		& DRPO & -0.4 & -0.2 & 0.6 & 1.3 & 51.9 & 49.3 \\
		& SDFT & -1.8 & -1.4 & 1.5 & 0.4 & 50.5 & 48.0 \\
		& MedKgSD & 4.1 & 3.6 & 0.2 & 1.0 & 55.5 & 53.0 \\
		\midrule
		\multirow{4}{*}{\shortstack{MedVLThinker\\-3B}}
		& SFT & -0.7 & -1.1 & 1.3 & -2.9 & 51.0 & 48.7 \\
		& DAPO & -2.0 & -1.1 & 1.6 & 3.2 & 50.6 & 48.3 \\
		& SDFT & -5.5 & -4.3 & 4.6 & 1.3 & 49.1 & 45.5 \\
		& MedKgSD & 0.9 & 1.4 & 0.1 & 3.5 & 52.7 & 51.4 \\
		\bottomrule
	\end{tabular}
\end{table*}

\begin{table*}[!t]
	\centering
	\caption{Stage-wise continual-learning matrix derived from Table~\ref{tab:main_cl_two_stage_compact}. Prior entries average the five prior tasks over Acc/F1. Reasoning and Understanding entries average Acc/F1 for the corresponding incoming task. Final Seen Avg. averages all tasks observed by the final checkpoint. Reason. and Underst. denote Reasoning and Understanding.}
	\label{tab:stagewise_cl_matrix}
	\footnotesize
	\setlength{\tabcolsep}{1.6pt}
	\renewcommand{\arraystretch}{1.05}
	\begin{tabular}{ll*{7}{C{1.30cm}}}
		\toprule
		Backbone & Method
		& \shortstack{Base\\Prior}
		& \shortstack{Stage 1\\Prior}
		& \shortstack{Stage 1\\Reason.}
		& \shortstack{Stage 2\\Prior}
		& \shortstack{Stage 2\\Reason.}
		& \shortstack{Stage 2\\Underst.}
		& \shortstack{Final\\Seen Avg.} \\
		\midrule
		\multirow{5}{*}{QoQ-Med-7B}
		& Base & 62.0 & -- & -- & -- & -- & -- & -- \\
		& SFT & 62.0 & 61.4 & 16.8 & 61.4 & 14.7 & 18.9 & 48.6 \\
		& DRPO & 62.0 & 62.1 & 16.1 & 61.6 & 17.4 & 20.2 & 49.3 \\
		& SDFT & 62.0 & 60.5 & 15.5 & 60.2 & 15.9 & 19.2 & 48.0 \\
		& MedKgSD & 62.0 & 65.7 & 19.2 & 66.1 & 20.2 & 19.8 & 53.0 \\
		\midrule
		\multirow{5}{*}{\shortstack{MedVLThinker\\-3B}}
		& Base & 60.5 & -- & -- & -- & -- & -- & -- \\
		& SFT & 60.5 & 60.5 & 17.1 & 59.8 & 14.1 & 27.8 & 48.7 \\
		& DAPO & 60.5 & 59.8 & 17.8 & 58.5 & 20.9 & 24.7 & 48.3 \\
		& SDFT & 60.5 & 59.8 & 16.9 & 55.0 & 18.2 & 25.3 & 45.5 \\
		& MedKgSD & 60.5 & 61.1 & 18.4 & 61.4 & 21.9 & 31.0 & 51.4 \\
		\bottomrule
	\end{tabular}
\end{table*}

\subsection{Additional Continual-Learning Diagnostics}
\label{sec:app_cl_diagnostics}

We further derive continual-learning diagnostics from the stage-wise results in Table~\ref{tab:main_cl_two_stage_compact}. These diagnostics re-express the same evaluation matrix using standard continual-learning views. We report only quantities that can be computed from the evaluated checkpoints. In particular, we do not report strict forward transfer because the protocol does not evaluate every incoming task immediately before its own adaptation stage. Reporting such a number from the base model alone would conflate zero-shot capability with transfer from the preceding stage.

For each method, prior BWT is the final prior-task average minus the base prior-task average. Old-task BWT and average forgetting are computed over tasks that are already available before the final stage: the five prior-task Acc/F1 pairs and the reasoning-task Acc/F1 pair after Stage 1. Average incremental accuracy (AIA) averages the mean performance over all tasks observed after Stage 1 and after Stage 2. All values are percentages and are derived from the displayed Acc/F1 values in Table~\ref{tab:main_cl_two_stage_compact}.

Table~\ref{tab:stagewise_cl_matrix} gives the corresponding lower-triangular view used to compute the diagnostics. The matrix separates the base prior-task anchor, the reasoning-stage checkpoint, and the final understanding-stage checkpoint. This view is useful because it distinguishes three effects that are collapsed in the main table: prior-task preservation, reasoning-task retention after the second stage, and adaptation to the final understanding task.

\begin{figure*}[!t]
	\centering
	\includegraphics[width=\textwidth]{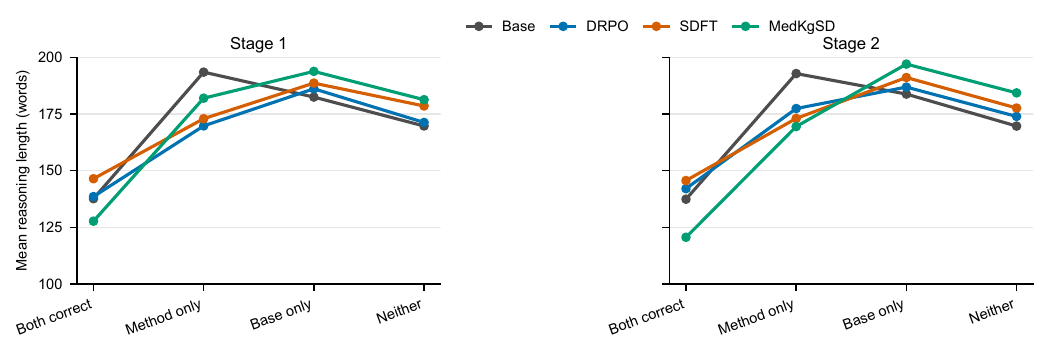}
	\caption{Trace-length dynamics for QoQ-Med prior-task transfer. Samples are grouped by correctness relative to the base model. Method-only buckets correspond to cases where the adapted method is correct but the base model is wrong; base-only buckets show the opposite. MedKgSD gains are not accompanied by uniformly longer traces, showing that the observed gains do not require uniformly longer traces.}
	\label{fig:qoq_trace_length_dynamics}
\end{figure*}

\subsection{Positive Backward Transfer and Trace-Length Dynamics}

We observed an initially counterintuitive pattern in the QoQ-Med continual-learning runs: after adaptation, several prior OmniMedVQA tasks improve rather than merely being retained. To audit whether this gain is only a byproduct of longer explanations, we recompute correctness from the extracted answer letter and measure the word count inside each generated \texttt{<think>} segment. For MedXpertQA, repeated rollout entries are normalized to the corresponding evaluation sample before computing the aggregate statistics.

Figure~\ref{fig:qoq_trace_length_dynamics} separates samples by whether the base model and each adapted method are correct. The MedKgSD-only-correct bucket is consistently shorter than the corresponding base traces, whereas base-only and jointly incorrect samples tend to have longer adapted traces. This suggests that the prior-task improvement is not explained by verbose reasoning alone. The shorter traces are consistent with more concise answers on these samples, but length alone does not establish that the reasoning is more accurate or better grounded. The length statistic is only a proxy for trace behavior, so we use it as an observational diagnostic rather than as an optimization target.

\FloatBarrier
\section{Knowledge Context and Prompt Details}
\label{sec:app_knowledge_prompts}

\subsection{KG Concept Construction and Context Serialization}
\label{sec:app_kg_construction}

We construct KG contexts in two stages: a task-level concept space is built once for each incoming adaptation task, and sample-specific teacher contexts are then selected from that concept space. The lexical matching procedure produces a bounded set of candidate concepts, which may include noisy or weakly related entries. TSE calibrates the resulting teacher distributions during distillation.

We instantiate the KG with PrimeKG and retain biomedical edges whose endpoints belong to the node types used by our method: disease, phenotype, anatomy, gene/protein, biological process, pathway, and drug. For each adaptation task, we extract candidate lookup terms from three task-level sources: the training questions, the task modality description, and the task-level answer vocabulary. The answer vocabulary is used only as a broad label-space prior for the task. It is aggregated across the adaptation split and is not the gold answer for any particular sample. OmniMedVQA prior-task examples and held-out MedXpertQA-MM examples are not used to construct KG contexts.

Candidate terms are normalized by lowercasing, splitting compact medical labels, removing generic prompt words, and adding modality priors such as retina-related terms for fundus images or cell/tissue terms for microscopy. We then retrieve PrimeKG nodes by token overlap and rank them with a deterministic score combining seed-term overlap, modality overlap, and a node-type prior. The default task-level limits are 64 seed terms, 128 retained concepts, and at most 16 neighboring relations per retained concept. This ranking produces a bounded concept space before any per-sample context is generated.

For each training sample, we generate four teacher-side KG views by cycling through label-space-centered, modality-centered, phenotype-centered, and mechanism-centered context types. Each view scores nodes from the task-level concept space using the sample question, the sample modality, and the task-level answer vocabulary. The context selector does not use the sample-specific answer choices or the gold label when selecting KG concepts. Each view keeps up to eight selected concepts and up to ten relations connected to those concepts, and the serialized text is capped at 2048 characters.

The serialized KG block begins with a safety sentence stating that the KG context is a biomedical prior and may not determine the image finding by itself. This sentence is part of the teacher prompt by construction. It is included because KG relations can define plausible clinical concepts without establishing whether the visual evidence is present in the image. The student prompt never receives this KG block during training or inference.

\subsection{Prompt Templates}
\label{sec:app_prompt_templates}

Figure~\ref{fig:prompt_templates} gives the student, teacher, and KG context wrappers. Both policies receive the image, question, and choices; the teacher additionally receives the serialized biomedical context. The answer-only wrappers require the same output format for answer extraction. The teacher wrapper instructs the model to ignore irrelevant KG concepts and ground its decision in the image.

The reasoning traces in the qualitative cases are presented separately from these answer-only templates. They illustrate output behavior, but do not specify the generation configuration used to obtain those traces.

\clearpage
\begingroup
		\begin{methodbridgebox}[breakable]
			\footnotesize
			\noindent\textbf{Student system prompt.}
			\begin{itemize}
				\setlength{\itemsep}{2pt}
				\setlength{\parskip}{0pt}
				\setlength{\parsep}{0pt}
				\item \textbf{Role.} You are a careful medical visual question-answering assistant. You answer medical image questions using only the provided image, question, and answer choices.
				\item \textbf{Task.} Inspect the image, understand the question, compare all candidate choices, and select the single option that is best supported by the visual evidence.
				\item \textbf{Grounding.} Do not rely on external knowledge, hidden context, or assumptions that are not supported by the image and question. If multiple choices seem plausible, choose the one most directly supported by the visible findings.
				\item \textbf{Output rule.} Return exactly one option from the provided choices. If choices are labeled, use the exact format \texttt{\textless letter\textgreater. \textless option text\textgreater}. Do not include explanations, reasoning steps, confidence scores, or alternative answers.
			\end{itemize}
			\noindent\textbf{Student user template.}
			The user message contains the image input followed by the original question and choices:
			\begin{quote}
				\footnotesize
				\texttt{[image(s)]}\par
				\texttt{[Question]}\par
				Answer with one of the following:\par
				\texttt{[Choice 1]}\par
				\texttt{[Choice 2]}\par
				\texttt{[...]}\par
				Instruction: Select exactly one answer from the options above. Return only the exact option as written. For labeled options, use \texttt{\textless letter\textgreater. \textless option text\textgreater}. Do not add any explanation.
			\end{quote}
		\end{methodbridgebox}
		
		\begin{methodbridgebox}[breakable]
			\footnotesize
			\noindent\textbf{Teacher system prompt.}
			\begin{itemize}
				\setlength{\itemsep}{2pt}
				\setlength{\parskip}{0pt}
				\setlength{\parsep}{0pt}
				\item \textbf{Role.} You are a same-backbone teacher model for medical visual question answering. You receive the same image, question, and choices as the student, together with teacher-only biomedical KG context.
				\item \textbf{Task.} Re-evaluate the student-facing VQA input under the supplied KG-derived privileged condition. Use the KG context to clarify medically relevant diseases, anatomical entities, phenotypes, mechanisms, or relations when they help distinguish the choices.
				\item \textbf{Grounding.} Treat the KG context as biomedical prior knowledge, not as an answer key. The final decision must remain grounded in the image and question. Do not infer visual findings that contradict the image, and ignore KG concepts that are irrelevant to the current sample.
				\item \textbf{Output rule.} Do not expose the KG text in the final response. Return exactly one option in the same format required of the student, with no explanation, rationale, confidence score, or extra text.
			\end{itemize}
			\noindent\textbf{Teacher user template.}
			The teacher receives the same image, question, choices, and answer-format instruction as the student, followed by:
			\begin{quote}
				\footnotesize
				Teacher-only biomedical KG context:\par
				\texttt{[Serialized KG context]}\par
				Use the KG context only as biomedical prior knowledge. The final answer must still be exactly one option from the choices above.
			\end{quote}
		\end{methodbridgebox}
		
		\noindent\begin{minipage}{\linewidth}
\begin{methodbridgebox}[breakable]
			\footnotesize
			\noindent\textbf{KG context template.}
			\begin{itemize}
				\setlength{\itemsep}{2pt}
				\setlength{\parskip}{0pt}
				\setlength{\parsep}{0pt}
				\item \textbf{Role.} This block represents teacher-only biomedical prior knowledge derived from KG concepts and relations. It is used only to condition the teacher during distillation and is not provided to the student at deployment.
				\item \textbf{Content.} The context contains a compact set of candidate biomedical concepts and relation triples, which may cover label-space concepts, modality-related entities, clinical phenotypes, anatomical structures, and disease mechanisms.
				\item \textbf{Constraint.} The KG context may be incomplete, noisy, or only partially relevant. It should support clinical disambiguation but should not override visual grounding. We keep a bounded number of concepts and relations and truncate the serialized text to a fixed length budget.
			\end{itemize}
			\noindent\textbf{Serialized context template.}
			\begin{quote}
				\footnotesize
				This KG context is a biomedical prior and may not determine the image finding by itself.\par
				- Concepts: \texttt{[concept 1; concept 2; ...; concept m]}\par
				- Relations:\par
				\texttt{1. [source concept] --[relation]--> [target concept]}\par
				\texttt{2. [...]}
			\end{quote}
		\end{methodbridgebox}

	\captionof{figure}{Prompt templates used by MedKgSD. The student and teacher share the same image, question, choices, and answer-format instruction; only the teacher receives the additional KG context. This preserves the deployment interface while allowing the teacher policy to express how structured biomedical priors change its distribution over the student-generated trajectory.}
	\label{fig:prompt_templates}

\end{minipage}
\endgroup

\FloatBarrier
\section{Qualitative Case Studies}\label{sec:app_case_comparison}
\subsection{Comparison with SDFT}
\begin{figure}[H]
	\centering 
	\includegraphics[width=\textwidth]{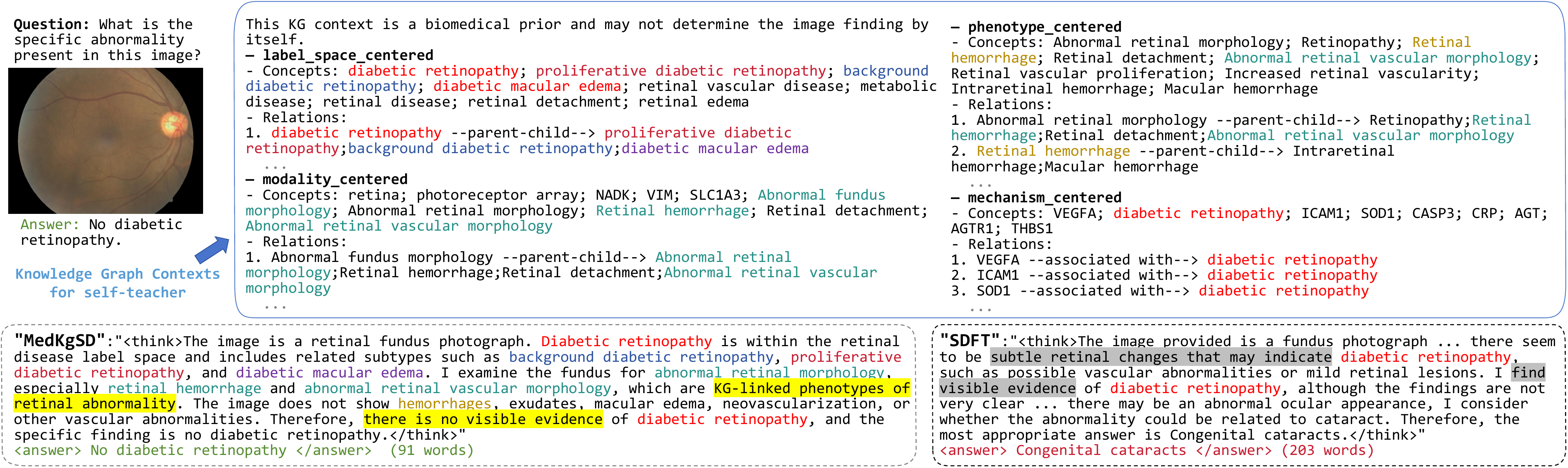}
	\caption{Case study of a representative retinal fundus VQA question. MedKgSD conditions the self-teacher with KG contexts centered on the label space, imaging modality, retinal phenotype, and biomedical mechanism. Guided by these contexts, MedKgSD focuses on clinically relevant retinal abnormalities and answers "no diabetic retinopathy", while SDFT produces an incorrect cataract diagnosis. The key KG-linked clinical entities are highlighted.}       
	\label{fig:case_study}       
\end{figure}

We present a representative fundus VQA case in Fig.~\ref{fig:case_study} to illustrate how KG-guided self distillation affects the model's reasoning. 
The question asks for the specific abnormality in a retinal fundus image, with the ground-truth answer being no diabetic retinopathy.
For MedKgSD, teacher-side KG contexts organize candidate clinical concepts around diabetic retinopathy, retinal morphology, retinal hemorrhage, and abnormal retinal vascular morphology.
Guided by these structured concepts and relations, MedKgSD checks for the absence of hemorrhages, exudates, macular edema, neovascularization, and vascular abnormalities before giving the correct answer.
In contrast, SDFT produces a longer, less focused trace, first hypothesizing subtle diabetic retinopathy-related changes and then drifting toward congenital cataracts.
This example illustrates a difference in the generated traces. A single qualitative comparison does not isolate the effect of KG conditioning; the controlled comparisons in the main paper provide the quantitative evidence.

\subsection{KG-Grounded Case Trajectory}

\begin{figure*}[t]
	\centering
	\begin{minipage}{0.98\textwidth}
		\begin{kgtrajectorybox}[Complete KG-grounded trajectory for Diabetic Retinopathy (part 1)]
			\scriptsize
			\begin{minipage}[t]{0.22\textwidth}
				\centering
				\includegraphics[width=\linewidth]{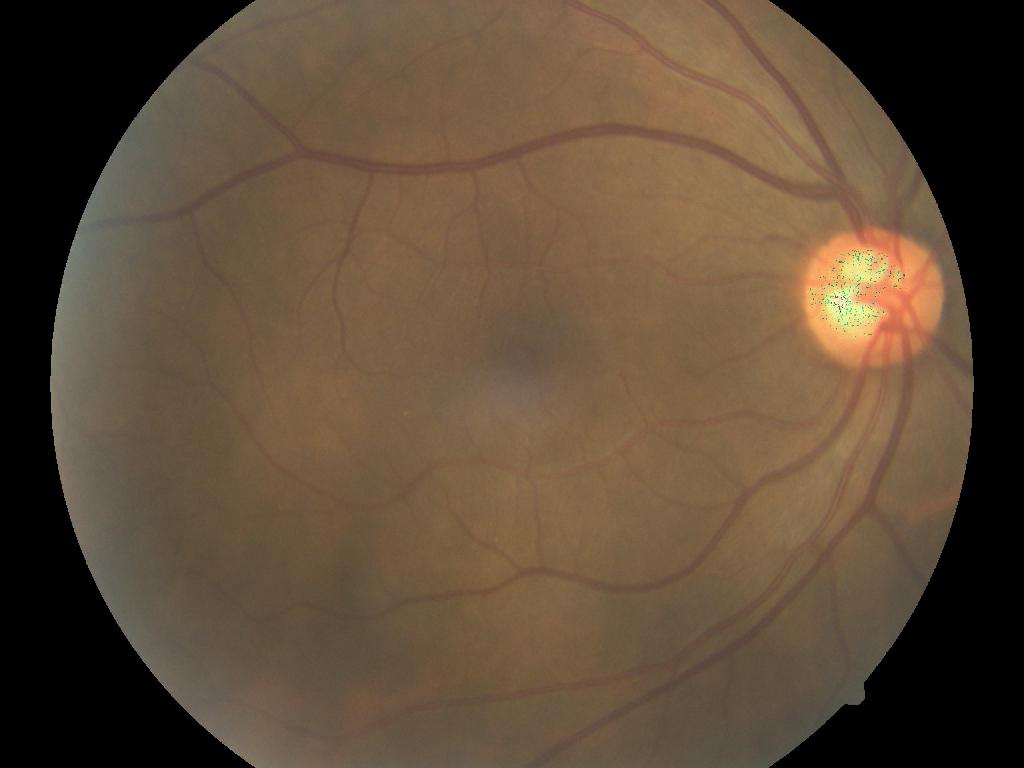}\\[-1pt]
				\textbf{Image:} retinal fundus photograph
			\end{minipage}
			\hfill
			\begin{minipage}[t]{0.73\textwidth}
				\textbf{Task.} OmniMedVQA lesion-grading prior evaluation.\\
				\textbf{Question.} What is the specific abnormality present in this image?\\
				\textbf{Answer choices.} A. Congenital cataracts; B. Corneal ulcer; C. No diabetic retinopathy.; D. Retinal detachment.\\
				\textbf{Gold answer.} C: No diabetic retinopathy.\\
				\textbf{MedKgSD output.} \texttt{\textless answer\textgreater} No diabetic retinopathy \texttt{\textless/answer\textgreater}
			\end{minipage}
			
			\medskip
			\noindent\textbf{MedKgSD reasoning trace.}
			The image is a retinal fundus photograph. Diabetic retinopathy is within the retinal disease label space and includes related subtypes such as background diabetic retinopathy, proliferative diabetic retinopathy, and diabetic macular edema. I examine the fundus for abnormal retinal morphology, especially retinal hemorrhage and abnormal retinal vascular morphology, which are KG-linked phenotypes of retinal abnormality. The image does not show hemorrhages, exudates, macular edema, neovascularization, or other vascular abnormalities. Therefore, there is no visible evidence of diabetic retinopathy, and the specific finding is no diabetic retinopathy.
			
			\medskip
			\noindent\textbf{Context 0: label-space-centered}
			\begin{itemize}
				\setlength{\itemsep}{0pt}
				\setlength{\parsep}{0pt}
				\setlength{\parskip}{0pt}
				\item \textbf{Prior note:} This KG context is a biomedical prior and may not determine the image finding by itself.
				\item \textbf{Concepts:} diabetic retinopathy; proliferative diabetic retinopathy; background diabetic retinopathy; diabetic macular edema; retinal vascular disease; metabolic disease; retinal disease; retinal detachment; retinal edema.
				\item \textbf{Relations:}
				\begin{enumerate}
					\setlength{\itemsep}{0pt}
					\setlength{\parsep}{0pt}
					\setlength{\parskip}{0pt}
					\item diabetic retinopathy --parent-child--\textgreater{} proliferative diabetic retinopathy
					\item diabetic retinopathy --parent-child--\textgreater{} background diabetic retinopathy
					\item diabetic retinopathy --parent-child--\textgreater{} diabetic macular edema
					\item retinal vascular disease --parent-child--\textgreater{} diabetic retinopathy
					\item metabolic disease --parent-child--\textgreater{} diabetic retinopathy
					\item retinal disease --parent-child--\textgreater{} retinal detachment
					\item retinal disease --parent-child--\textgreater{} retinal vascular disease
					\item retinal disease --parent-child--\textgreater{} retinal edema
				\end{enumerate}
			\end{itemize}
			
			\medskip
			\noindent\textbf{Context 1: modality-centered}
			\begin{itemize}
				\setlength{\itemsep}{0pt}
				\setlength{\parsep}{0pt}
				\setlength{\parskip}{0pt}
				\item \textbf{Prior note:} This KG context is a biomedical prior and may not determine the image finding by itself.
				\item \textbf{Concepts:} retina; photoreceptor array; NADK; VIM; SLC1A3; Abnormal fundus morphology; Abnormal retinal morphology; Retinal hemorrhage; Retinal detachment; Abnormal retinal vascular morphology.
				\item \textbf{Relations:}
				\begin{enumerate}
					\setlength{\itemsep}{0pt}
					\setlength{\parsep}{0pt}
					\setlength{\parskip}{0pt}
					\item retina --parent-child--\textgreater{} photoreceptor array
					\item NADK --expression present--\textgreater{} retina
					\item VIM --expression present--\textgreater{} retina
					\item SLC1A3 --expression present--\textgreater{} retina
					\item Abnormal fundus morphology --parent-child--\textgreater{} Abnormal retinal morphology
					\item Abnormal retinal morphology --parent-child--\textgreater{} Retinal hemorrhage
					\item Abnormal retinal morphology --parent-child--\textgreater{} Retinal detachment
					\item Abnormal retinal morphology --parent-child--\textgreater{} Abnormal retinal vascular morphology
				\end{enumerate}
			\end{itemize}
		\end{kgtrajectorybox}
	\end{minipage}
	\caption{PrimeKG-grounded diabetic-retinopathy case trajectory, part 1. The panel shows the original fundus image, question, answer choices, extracted MedKgSD answer, reasoning trace, and the first two teacher-side KG views. The label-space context enumerates diabetic-retinopathy subtypes and related retinal diseases, while the modality-centered context anchors the sample to fundus and retinal morphology concepts.}
	\label{fig:dr_primekg_trajectory_a}
\end{figure*}

We include one complete retinal-fundus example to make the teacher-side KG condition auditable at the sample level. 
Figures~\ref{fig:dr_primekg_trajectory_a} and~\ref{fig:dr_primekg_trajectory_b} report the complete context rather than a shortened post-hoc summary. We keep label-space, modality, phenotype, and mechanism-centered views, including relations that are only indirectly useful, so that the reader can inspect what the teacher received. The displayed reasoning trace is used as case-level evidence; evaluation still depends on the extracted final answer span. This distinction matters because MedKgSD is not given the KG context at inference time, and the KG context is not treated as an oracle that bypasses image grounding.

\begin{figure*}[t]
	\centering
	\begin{minipage}{0.98\textwidth}
		\begin{kgtrajectorybox}[Complete KG-grounded trajectory for Diabetic Retinopathy (part 2)]
			\scriptsize
			\noindent\textbf{Context 2: phenotype-centered}
			\begin{itemize}
				\setlength{\itemsep}{0pt}
				\setlength{\parsep}{0pt}
				\setlength{\parskip}{0pt}
				\item \textbf{Prior note:} This KG context is a biomedical prior and may not determine the image finding by itself.
				\item \textbf{Concepts:} Abnormal retinal morphology; Retinopathy; Retinal hemorrhage; Retinal detachment; Abnormal retinal vascular morphology; Retinal vascular proliferation; Increased retinal vascularity; Intraretinal hemorrhage; Macular hemorrhage.
				\item \textbf{Relations:}
				\begin{enumerate}
					\setlength{\itemsep}{0pt}
					\setlength{\parsep}{0pt}
					\setlength{\parskip}{0pt}
					\item Abnormal retinal morphology --parent-child--\textgreater{} Retinopathy
					\item Abnormal retinal morphology --parent-child--\textgreater{} Retinal hemorrhage
					\item Abnormal retinal morphology --parent-child--\textgreater{} Retinal detachment
					\item Abnormal retinal morphology --parent-child--\textgreater{} Abnormal retinal vascular morphology
					\item Abnormal retinal vascular morphology --parent-child--\textgreater{} Retinal vascular proliferation
					\item Abnormal retinal vascular morphology --parent-child--\textgreater{} Increased retinal vascularity
					\item Retinal hemorrhage --parent-child--\textgreater{} Intraretinal hemorrhage
					\item Retinal hemorrhage --parent-child--\textgreater{} Macular hemorrhage
				\end{enumerate}
			\end{itemize}
			
			\medskip
			\noindent\textbf{Context 3: mechanism-centered}
			\begin{itemize}
				\setlength{\itemsep}{0pt}
				\setlength{\parsep}{0pt}
				\setlength{\parskip}{0pt}
				\item \textbf{Prior note:} This KG context is a biomedical prior and may not determine the image finding by itself.
				\item \textbf{Concepts:} VEGFA; diabetic retinopathy; ICAM1; SOD1; CASP3; CRP; AGT; AGTR1; THBS1.
				\item \textbf{Relations:}
				\begin{enumerate}
					\setlength{\itemsep}{0pt}
					\setlength{\parsep}{0pt}
					\setlength{\parskip}{0pt}
					\item VEGFA --associated with--\textgreater{} diabetic retinopathy
					\item ICAM1 --associated with--\textgreater{} diabetic retinopathy
					\item SOD1 --associated with--\textgreater{} diabetic retinopathy
					\item CASP3 --associated with--\textgreater{} diabetic retinopathy
					\item CRP --associated with--\textgreater{} diabetic retinopathy
					\item AGT --associated with--\textgreater{} diabetic retinopathy
					\item AGTR1 --associated with--\textgreater{} diabetic retinopathy
					\item THBS1 --associated with--\textgreater{} diabetic retinopathy
				\end{enumerate}
			\end{itemize}
		\end{kgtrajectorybox}
	\end{minipage}
	\caption{PrimeKG-grounded diabetic-retinopathy case trajectory, part 2. The panel continues the same teacher-side context with phenotype-centered and mechanism-centered PrimeKG relations.}
	\label{fig:dr_primekg_trajectory_b}
\end{figure*}

\FloatBarrier
\subsection{Boundary Failure Case on Modality Recognition}
\label{sec:appendix_modality_boundary_case}

We include one failure case to clarify the boundary of KG-conditioned self distillation. The example comes from the modality-recognition prior task, where the correct decision depends mainly on image scale and acquisition format rather than on disease, anatomy, or phenotype relations. This setting separates a shallow visual-format cue from the type of structured biomedical prior that MedKgSD is designed to exploit. The case should therefore be read as a boundary condition for context reliability, not as evidence that KG conditioning is harmful in general.

\begin{figure}[H]
	\centering
	\begin{minipage}{0.96\textwidth}
		\begin{boundarycasebox}[Boundary case: shallow modality cue versus biomedical semantic prior]
			\small
			\textbf{Case.} \texttt{ALL Challenge\_0058} from the QoQ-Med modality prior task.
			
			\textbf{Question.} What modality of imaging is utilized to capture this picture?
			
			\textbf{Answer choices.} A. Magnetic Resonance Imaging (MRI); B. PET scan; C. Ultrasound; D. Microscopy.
			
			\textbf{Ground truth.} D. Microscopy.
			
			\vspace{2pt}
			\begin{tabularx}{\linewidth}{@{}>{\centering\arraybackslash}p{1.75cm}>{\centering\arraybackslash}p{1.25cm}>{\centering\arraybackslash}p{1.35cm}>{\centering\arraybackslash}X@{}}
				\toprule
				Model & Answer & Status & Trace behavior \\
				\midrule
				Base & D & Correct & Identifies the cell-level appearance and rules out whole-body modalities such as MRI, PET, and ultrasound. \\
				DRPO & D & Correct & Also anchors the decision on cellular detail, color staining, and microscopy-scale structure. \\
				SDFT & A & Wrong & Maps the isolated colored object to cross-sectional soft-tissue imaging and selects MRI. \\
				MedKgSD & A & Wrong & Emphasizes MRI-like soft-tissue contrast and color-coded diagnostic imaging, despite the microscopy cue. \\
				\bottomrule
			\end{tabularx}
			
			\vspace{3pt}
			\textbf{KG context audit.} The curated context for this sample is partially correct rather than purely noisy: it contains \emph{microscopy}, \emph{optical microscope}, \emph{hematology microscopy}, and \emph{color-stained cellular image}, but it also contains MRI-related attractors such as \emph{magnetic resonance imaging}, \emph{MRI contrast}, \emph{soft tissue image}, and \emph{MRI signal generation}. Several relations explicitly support the correct modality, e.g., \emph{optical microscope captures color-stained cellular image} and \emph{cellular morphology supports microscopy classification}. At the same time, relations such as \emph{MRI contrast can show irregular tissue-like regions} and \emph{MRI signal generation supports magnetic resonance imaging} provide a competing diagnostic-imaging interpretation.
			
			\textbf{Interpretation.} The error illustrates an over-semanticization mode: when the answer is determined by a low-level visual-format cue, a teacher conditioned on biomedical concepts can still be pulled toward a plausible clinical-imaging explanation. This does not contradict the positive transfer observed on anatomy, lesion, disease, and biological-attribute tasks, where structured medical concepts are more directly relevant. Instead, the case motivates the reliability checks used in MedKgSD: KG-conditioned teacher signals should be trusted most when the task requires biomedical relational knowledge, and down-weighted or audited when the decision is primarily a modality or acquisition-format cue.
		\end{boundarycasebox}
	\end{minipage}
	\caption{Boundary failure case on modality recognition. The case isolates a shallow visual-format decision where direct microscopy cues are sufficient, but KG-conditioned reasoning can be attracted by clinically plausible MRI semantics.}
	\label{fig:appendix_modality_boundary_case}
\end{figure}

\FloatBarrier
\section{Limitations and Impact}
\label{sec:appendix_limitations_impact}

\subsection{Limitations and Future Work}
\label{sec:appendix_limitations_future}

MedKgSD is designed for continual medical VQA adaptation where the student follows the standard deployment input, while KG-derived privileged knowledge conditions are available only to the teacher side during training. This design keeps the inference interface unchanged, but it also limits what the method can claim. The present experiments evaluate two medical VQA backbones, a two-stage adaptation stream, and a fixed set of prior-task anchors. They do not establish behavior under longer clinical task streams, multi-turn clinical dialogue, longitudinal patient data, report generation, or institution-level distribution shift. Extending the evaluation to longer streams and more heterogeneous medical workflows is therefore a necessary next step.

The KG context used by MedKgSD should be interpreted as a structured biomedical prior rather than as a sample-level explanation or an answer oracle. Even when the selected concepts are clinically meaningful, the KG view may be incomplete, partially irrelevant, or too coarse for visually shallow decisions. The modality-recognition failure case illustrates this boundary: a low-level acquisition-format cue can be easier to solve from the image than from disease- or phenotype-centered semantics. Future work should improve multimodal entity linking, task-aware KG view selection, and context reliability estimation, especially for cases where visual format, staining, or acquisition scale determines the answer.

Token-selective entropy calibration provides a way to weight KG-conditioned teacher policies by their decisiveness on student-visited trajectories, but it is not a factuality verifier for the KG. A low-entropy teacher signal indicates that a context-conditioned policy is more confident on a particular trajectory; it does not prove that the retrieved biomedical relations are complete or causally sufficient for the visual finding. More direct factuality checks, adversarial context perturbations, and calibration analyses across correct and incorrect predictions would make the reliability mechanism more transparent.

The prior-policy retention term is evaluated here as a lightweight constraint against harmful drift. It can preserve prior capabilities and, in related medical tasks, may coincide with positive backward transfer. This should not be read as a guarantee against forgetting in all streams. In longer or more conflicting task sequences, the same constraint may trade off against plasticity. Future work should study adaptive retention schedules, memory-efficient prior-policy approximations, and standard continual-learning diagnostics over longer streams.

MedKgSD also introduces training-time overhead because teacher-side KG-conditioned policies require additional forward computation. This overhead is acceptable for the present experimental setting, but it may grow for larger backbones, larger context banks, or frequent model updates. Future work should study context caching, adaptive context budgets, and smaller teacher mixtures.

\subsection{Impact Statement}
\label{sec:appendix_impact_statement}

MedKgSD aims to make medical multimodal self distillation more reliable under continual adaptation by using structured biomedical knowledge as teacher-side privileged conditioning. A positive impact of this direction is that medical MLLMs may adapt to new VQA-style tasks while retaining useful prior behavior, without requiring reward engineering or a separate external teacher model at inference time. Because the KG is used only during training, the deployed student remains compatible with the same input format as the base model.

The method also carries risks that are specific to medical AI. Biomedical KGs and medical VQA datasets can encode incomplete, biased, or outdated knowledge, and a model trained with such signals may produce overconfident explanations when the visual evidence is ambiguous. KG-conditioned reasoning can also over-semanticize cases whose answer depends on shallow visual cues, as shown in the modality boundary case. These risks are more consequential in clinical settings, where an incorrect answer or persuasive but unsupported rationale could affect downstream decisions.

We therefore view MedKgSD as a training methodology for controlled medical VQA research, not as a standalone diagnostic system. Any clinical use would require prospective validation, dataset-governance review, bias and subgroup evaluation, and human oversight. The analyses in this appendix, including prompt disclosure, KG trajectory inspection, training-time reporting, continual-learning diagnostics, and boundary failure cases, are intended to make the method's assumptions and failure modes visible rather than to imply clinical readiness.

\FloatBarrier
\end{document}